\documentclass[12pt,a4paper]{article}
\usepackage[T1]{fontenc}
\usepackage[utf8]{inputenc}
\usepackage[margin=1in]{geometry}
\usepackage{amsmath,amssymb}
\usepackage{newtxtext,newtxmath}
\usepackage{graphicx,booktabs,longtable,array,calc,multirow}
\usepackage{setspace,caption,placeins}
\usepackage[hidelinks]{hyperref}
\hypersetup{pdftitle={Physics-Informed Transformer for Cross-Turbine Wind Power Forecasting: Enhancing Generalisability through Embedded Physical Constraints},pdfauthor={Mohammad Abdul Baseer, James Mandy, Prashant Kumar, Erick Giovani Sperandio Nascimento}}
\begin{document}
\begin{center}
{\Large\bfseries Physics-Informed Transformer for Cross-Turbine Wind Power Forecasting: Enhancing Generalisability through Embedded Physical Constraints\par}
\vspace{0.7em}
{\normalsize Mohammad Abdul Baseer\textsuperscript{1,2}, James Mandy\textsuperscript{1}, Prashant Kumar\textsuperscript{2,3,1}, \textsuperscript{*}Erick Giovani Sperandio Nascimento\textsuperscript{1,2,3,4}\par}
\vspace{0.5em}
{\small
\textsuperscript{1}Surrey Institute for People-Centred Artificial Intelligence, Faculty of Engineering and Physical Sciences, University of Surrey, Guildford, GU2 7XH, United Kingdom. \href{mailto:ma04676@surrey.ac.uk}{\nolinkurl{ma04676@surrey.ac.uk}}, \href{mailto:jm02058@surrey.ac.uk}{\nolinkurl{jm02058@surrey.ac.uk}}, \href{mailto:Erick.sperandio@surrey.ac.uk}{erick.sperandio@surrey.ac.uk}\par
\textsuperscript{2}Global Centre for Clean Research (GCARE), School of Engineering, Civil and Environmental Engineering and Physical Sciences, University of Surrey, Guildford, GU2 7XH, United Kingdom. \href{mailto:p.kumar@surrey.ac.uk}{\nolinkurl{p.kumar@surrey.ac.uk}}\par
\textsuperscript{3}Institute for Sustainability, University of Surrey, Guildford, GU2 7XH, United Kingdom. \href{mailto:p.kumar@surrey.ac.uk}{\nolinkurl{p.kumar@surrey.ac.uk}}\par
\textsuperscript{4}Stricto Sensu Department, SENAI CIMATEC University, Salvador, Bahia, Brazil. \href{mailto:erick.sperandio@fieb.org.br}{\nolinkurl{erick.sperandio@fieb.org.br}}
\par}
\end{center}
\begin{abstract}
Accurately forecasting wind power remains a significant challenge, particularly for models that do not incorporate relevant physical constraints. In this work, we introduce a Physics-Informed Transformer Neural Network for Wind (PIT-Wind) that directly embeds the core wind power equation into a Deep Learning (DL) framework by including a data-driven power coefficient (C\textsubscript{p}) in the loss function. The model's predictions were verified for physical consistency with the ideal gas relationship between pressure and temperature, confirming that the learned power, wind speed, and density outputs align with expected physical behaviour. This helps the model stay physically realistic while still learning from complex operational data. To rigorously test its generalisability, we trained the model on a turbine's data and evaluated it on a completely independent turbine. Our PIT-Wind clearly outperformed a standard Transformer, reaching an average Mean Absolute Error (MAE) of 283.396, Mean Square Error (MSE) of 159435, Root Mean Square Error (RMSE) of 395.482, Pearson R of 0.718, Fac2 of 0.530, and R-Square (R\textsuperscript{2}) of 0.472 across a 6-hour prediction horizon. Statistical tests (Kruskal-Wallis, \emph{p} = 7.182\,\ensuremath{\times}\,10\textsuperscript{-17}; Wilcoxon, \emph{p} = 0.000) confirm that the performance differences are highly significant. Interpretability analysis using SHapley Additive exPlanations (SHAP) identified that wind speed, rotor speed, and ambient temperature are the top predictors, as physical principles would suggest. The residuals from both models were found to be non-normally distributed, as shown by the Shapiro-Wilk test, underlining the complexity of multi-step forecasting in this domain. Model trustworthiness and robustness were supported by computational efficiency and uncertainty quantification using confidence and 95\% prediction intervals (CIs and PIs). The proposed PIT-Wind thus delivers more accurate, interpretable, and physically consistent wind power forecasts for reliable grid integration.
\end{abstract}

\textbf{Keywords:} Wind Power Forecasting, Physics-Informed Transformer, Deep Learning, Performance Metrics, Power Equation, Wilcoxon Signed-Rank Test, SHAP.

\section{Introduction}

\begin{figure}[htbp]
\centering
\includegraphics[width=0.746\linewidth,height=.72\textheight,keepaspectratio]{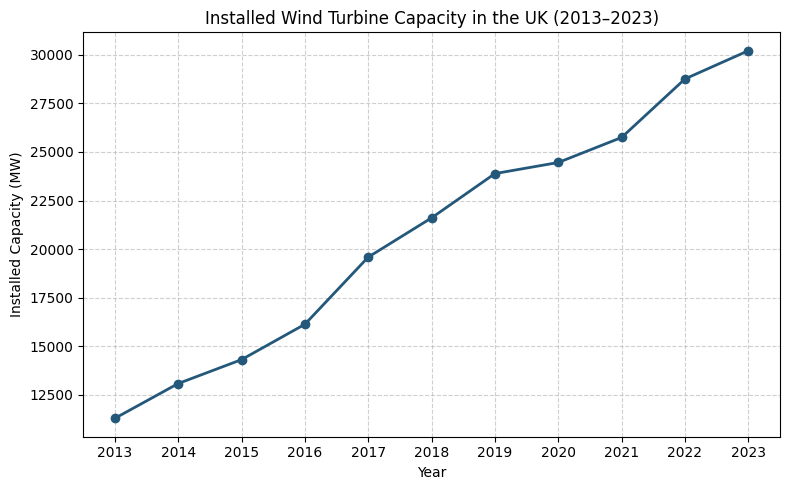}
\caption{Annual Installed Wind Power Capacity in the UK, 2013--2023 (Source: Energy Institute, 2024)}\label{fig:1}
\end{figure}

\begin{figure}[htbp]
\centering
\includegraphics[width=0.731\linewidth,height=.72\textheight,keepaspectratio]{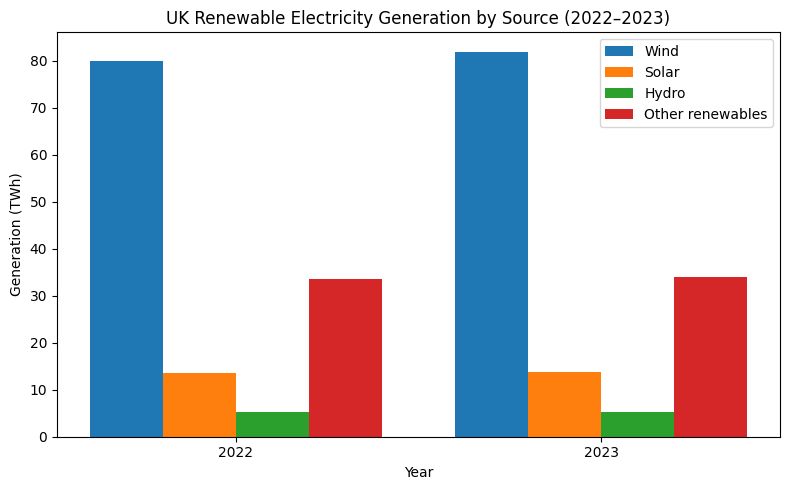}
\caption{Annual Wind-Generated Electricity in the UK, 2022--2023 (Source: Energy Institute, 2024)}\label{fig:2}
\end{figure}

The increasing global emphasis on sustainable energy systems has positioned wind power as a cornerstone of modern electricity generation due to its abundance, low environmental impact, and competitive cost (Algarni et al., 2023). The widespread adoption of wind energy, however, introduces operational challenges, primarily due to the variable and uncertain nature of wind, which complicates integration into power grids and makes accurate forecasting essential (Altintas et al., 2023). The rapid expansion of wind energy has positioned the United Kingdom (UK) as a global leader in renewable power generation. In 2023, the UK reached an installed wind capacity of 30,215 MW, more than double the capacity recorded in 2013 (11,282 MW), reflecting substantial year-on-year investment in the sector. This upward trend in installed wind power capacity over the past decade is illustrated in Figure~\ref{fig:1}. (Energy Institute, 2024). Similarly, actual electricity generation from wind has increased significantly, with wind turbines producing 82 TWh in 2023 accounting for over 60\% of the country's renewable electricity output and nearly 30\% of total electricity generation. The contribution of wind and other renewable sources to UK electricity generation in 2022 and 2023 is depicted in Figure~\ref{fig:2}. (Energy Institute, 2024). Such advances are not only critical for meeting national decarbonisation targets but also for ensuring energy security and reducing dependency on fossil fuels. These trends underscore the importance of robust forecasting and optimisation strategies to support the efficient integration of wind power into the UK.

Given the increasing share of wind power in the energy mix, accurate forecasting has become essential for grid stability and operational planning. Over the years, various forecasting methods have been developed to address this challenge. Traditionally, statistical approaches such as autoregressive (AR) and ARIMA models have been used for wind power prediction because of their simplicity and interpretability. Traditional statistical models provide a useful starting point for wind power forecasting, but they generally struggle to represent the irregular and evolving nature of wind, particularly in areas with varied terrain or in situations where weather conditions shift rapidly. Nonetheless, these models are limited in capturing the complex, nonlinear, and time-dependent behaviour characteristic of wind turbine data (Alsamamra et al., 2024). The development of machine learning (ML) and DL has led to the adoption of more advanced models, including multi-layer perceptrons (MLPs), long short-term memory networks (LSTMs) (Mohammadi et al., 2024), as well as Transformer-based models integrated with wavelet transform for wind energy forecasting (Nascimento et al., 2023).These data-driven methods have demonstrated improved accuracy in time series forecasting by modelling intricate relationships and long-range dependencies in wind power data. To address these challenges, this study develops a PIT-Wind that incorporates the fundamental wind-power equation through a data-driven C\textsubscript{p} term within its loss function, enabling physically coherent learning. The model's robustness and transferability are examined through a cross-turbine validation strategy, where training is performed on one turbine and testing on another. A broad set of metrics and statistical tests are employed to ensure rigorous comparison with a standard Transformer baseline. Model interpretability is investigated using SHAP analysis, revealing that wind speed, rotor speed, and ambient temperature dominate the predictions, consistent with physical principles.

The main hypothesis of this study is that embedding fundamental physical relationships within Transformer architectures enhances accuracy, generalisability, and interpretability while maintaining computational efficiency. Accordingly, the research aims to: (1) develop and evaluate a PIT-Wind for multi-step wind-power forecasting that incorporates the power equation through a C\textsubscript{p} term in its loss function; (2) assess the model's robustness and transferability through a cross-turbine validation strategy by training on one turbine and testing on an independent turbine; (3) perform a rigorous statistical evaluation using metrics such as MAE, MSE, NMAE, NMSE, Pearson R and R\textsuperscript{2}, supported by Wilcoxon and Kruskal Wallis significance tests; (4) apply SHAP-based explainable AI analysis to verify that key physical variables such as wind speed, rotor speed, and ambient temperature drive the predictions; and (5) evaluate model trustworthiness and robustness by analysing computational efficiency (training and inference times) and predictive uncertainty through CIs and PIs. Together, these objectives establish the PIT-Wind as a physically consistent, interpretable, and computationally efficient framework for reliable wind-power forecasting. The following section (Section 2) presents a detailed review of related literature and recent advances in physics-informed and Transformer-based approaches to wind-power prediction.

\section{Literature Review}
\subsection{Physics-Informed Machine Learning in Wind Power Systems}

The integration of physical principles with ML has become increasingly important in wind power forecasting, as researchers recognise the limitations of purely data-driven approaches. Traditional AI models, although accurate, often produce outputs that violate fundamental physical laws. Physics-informed neural networks (PINNs), as proposed by Raissi et al. (2019), overcome this limitation by incorporating governing equations directly into the learning process, ensuring that predictions remain consistent with the underlying physics. Building on this approach, Howland and Dabiri (2019) applied physics-informed machine learning to wind-farm modelling by integrating wake-flow physics with data-driven learning using operational data from the summer view wind farm. Their approach reduced prediction errors and provided physically interpretable insights into turbine-wake interactions compared with conventional wake and neural-network models. Schröder et al. (2022) further extended the concept through a transfer-learning-based framework, combining physics-based simulations with SCADA data to improve turbine-condition monitoring under limited data availability. More recently, Li et al. (2025) proposed a frequency-domain (FD-PINN) that reconstructs 3-D wind-field dynamics from sparse measurements by integrating wind-spectra and coherence-function models with neural architectures; while accurate, its computational cost may limit real-time deployment.

Collectively, these studies establish the foundation for physics-guided ML in wind energy and motivate scalable DL architectures that retain physical coherence, as further explored in Section 2.2 on Transformer-based approaches.

\subsection{Transformer Architectures in Wind Power Forecasting}

Wind-power forecasting has been significantly enhanced through DL models, which enable the capture of complex nonlinear dependencies that traditional statistical approaches often fail to represent. Among these models, Long Short-Term Memory (LSTM) networks have shown strong capability in modelling sequential dependencies and long-term temporal dynamics in wind-speed and power data (Song et al., 2020). More recently, Transformer architectures have been advanced by integrating domain-knowledge modules to improve physical interpretability and enhance stability in forecasting performance (Cheng et al., 2024). In parallel, PINNs have been employed to model wind-turbine dynamics by embedding structural and physical constraints directly into the learning process, thereby improving the consistency of data-driven predictions with physical principles (Huang \& Wang, 2022). Building on these advances, Transformer-based frameworks have gained increasing attention in wind-power forecasting owing to their self-attention mechanism, which effectively captures long-range dependencies in sequential data. Nascimento et al. (2023) introduced a hybrid framework that combined wavelet decomposition with a Transformer model to enhance short-term, multivariate wind-speed forecasting. The wavelet transform enabled the model to capture frequency-specific temporal patterns, thereby improving forecasting precision. However, the additional decomposition step increased computational complexity and limited real-time applicability. Building on this foundation, Huan et al. (2024) emphasised that many Transformer-based forecasting approaches still treat wind-power prediction purely as a statistical time-series problem, often neglecting the physical laws that govern energy conversion. Recent advances in spatio-temporal prediction have seen the emergence of models that jointly exploit spatial and temporal dependencies, including DL approaches such as graph neural networks and Transformer-based architectures, across domains including climate, agriculture, and renewable energy (Kumar et al., 2024). El-Saieed (2025) further demonstrated that Transformer architectures can overcome vanishing-gradient limitations inherent in recurrent models and are well suited for multi-step wind-power forecasting tasks.

\subsection{Physics-Informed Deep Learning for Wind Power Forecasting}

Recent progress in Physics-Informed Deep Learning (PI-DL) has shown strong potential to enhance both accuracy and reliability in wind-power forecasting. Unlike conventional models that rely purely on statistical correlations, PI-DL integrates governing physical laws into the learning process, ensuring consistency with energy-conversion principles such as the wind-power equation and fluid-dynamic constraints. Li and Zhang (2021) implemented a deep residual recurrent neural network (DR-RNN) with embedded structural equations to predict turbine dynamic responses under combined wind-and-wave loads, achieving higher accuracy and reduced computational cost compared with standard LSTM models. Zhang and Zhao (2023) extended PI-DL to develop the first digital twin for wind-farm flow systems, integrating Lidar measurements with the Navier-Stokes equations and actuator-disk modelling to reconstruct spatiotemporal flow fields with an average prediction error below 5 \%. Gijón et al. (2023) incorporated physical constraints on power, torque, and C\textsubscript{p} relationships into PINNs, enhancing prediction reliability across multiple turbines. Liu et al. (2024) introduced a physics-informed reinforcement-learning framework that embeds analytical wind-power expressions within a deep deterministic policy-gradient (DDPG) network, improving robustness under extreme weather scenarios and enabling adaptation with limited data.

Despite these advances, most PI-DL approaches remain confined to single-farm or simulation-based validations and often lack rigorous statistical testing or explainable-AI analysis. Furthermore, cross-turbine generalisability and explicit physics integration within advanced architectures such as Transformers remain under-explored. These limitations underscore the need for PIT-Wind based models capable of generating physically consistent, interpretable, and computationally efficient wind-power forecasts across diverse operational conditions.

\subsection{Comparative Overview of State-of-The-Art (SoTA) in Physics-Informed and Transformer-Based Wind-Power Forecasting}

To contextualise recent progress in Physics-Informed and Transformer-based wind-power forecasting, a comparative analysis of SoTA studies is presented in this section. The objective is to highlight how the proposed PIT-Wind framework differs from and advances beyond existing approaches in terms of physical integration, statistical validation, explainable-AI interpretation, and cross-dataset generalisability. Table~\ref{tab:1} summarises these works, outlining the key model types, incorporation of physical laws, statistical testing, interpretability techniques, and dataset-validation strategies.

\begingroup
\footnotesize
\setlength{\tabcolsep}{2pt}
\renewcommand{\arraystretch}{1.1}
\begin{longtable}[]{@{}
  >{\raggedright\arraybackslash}p{(\columnwidth - 10\tabcolsep) * \real{0.1385}}
  >{\raggedright\arraybackslash}p{(\columnwidth - 10\tabcolsep) * \real{0.1528}}
  >{\raggedright\arraybackslash}p{(\columnwidth - 10\tabcolsep) * \real{0.1956}}
  >{\raggedright\arraybackslash}p{(\columnwidth - 10\tabcolsep) * \real{0.1658}}
  >{\raggedright\arraybackslash}p{(\columnwidth - 10\tabcolsep) * \real{0.1528}}
  >{\raggedright\arraybackslash}p{(\columnwidth - 10\tabcolsep) * \real{0.1945}}@{}}
\caption{Comparative analysis of outlining the model types, incorporation of physical laws, statistical testing, interpretability techniques, and dataset-validation strategies}\label{tab:1} \\
\toprule
\begin{minipage}[b]{\linewidth}\raggedright
\textbf{Study}
\end{minipage} & \begin{minipage}[b]{\linewidth}\raggedright
\textbf{Models}
\end{minipage} & \begin{minipage}[b]{\linewidth}\raggedright
\textbf{Physics-Informed}
\end{minipage} & \begin{minipage}[b]{\linewidth}\raggedright
\textbf{Non-Parametric Statistical Tests}
\end{minipage} & \begin{minipage}[b]{\linewidth}\raggedright
\textbf{Explainable AI}
\end{minipage} & \begin{minipage}[b]{\linewidth}\raggedright
\textbf{Cross-Dataset Validation}
\end{minipage} \\
\midrule
\endfirsthead
\toprule
\begin{minipage}[b]{\linewidth}\raggedright
\textbf{Study}
\end{minipage} & \begin{minipage}[b]{\linewidth}\raggedright
\textbf{Models}
\end{minipage} & \begin{minipage}[b]{\linewidth}\raggedright
\textbf{Physics-Informed}
\end{minipage} & \begin{minipage}[b]{\linewidth}\raggedright
\textbf{Non-Parametric Statistical Tests}
\end{minipage} & \begin{minipage}[b]{\linewidth}\raggedright
\textbf{Explainable AI}
\end{minipage} & \begin{minipage}[b]{\linewidth}\raggedright
\textbf{Cross-Dataset Validation}
\end{minipage} \\
\midrule
\endhead
\bottomrule
\endlastfoot
\textbf{Raissi et al., 2019} & PINN (Feedforward NN, continuous/discrete time) & Yes (physics-constrained loss using PDEs) & No & No & No (simulations only) \\
\textbf{Zhang \& Zhao, 2023} & Physics-Informed DNN (PINN, FCNN, 12 layers) & Yes (Navier--Stokes PDEs + LIDAR measurements embedded in loss) & No & No & No (all results are SOWFA simulation/LES, not real multi-farm validation) \\
\textbf{Nascimento et al., 2023} & Transformer + Wavelet, LSTM baseline & No (standard Transformer; wavelet = feature augmentation only) & Yes (Wilcoxon signed-rank test) & No & Yes (train/test on separate heights \& sites in Bahia, Brazil, but not full cross-farm validation) \\
\textbf{Gijón et al., 2023} & PINN, NN, Evidential NN & Yes (physics constraints in NN loss for power, C\textsubscript{p}, torque) & No & Yes (Evidential uncertainty/\allowbreak intervals) & No (4 turbines in one farm) \\
\textbf{Liu et al., 2024} & DDPG-based Quantile Fitting NN, Physics-Informed RL & Yes (physical expressions in loss for extreme wind events) & No & No & No (single cold-wave event region) \\
\textbf{Feng et al., 2024} & UPINN (PINN + PPO-RL) & Yes (physics-informed, RL-aided PINN for PV, wind, storage equipment) & No & No & No (single utility/city, not cross-site) \\
\textbf{Li et al., 2025} & FD-PINN, standard NN & Yes (frequency-domain wind spectra, wind field physics in NN) & No & No & No (validated on simulations only) \\
\textbf{Welsh et al., 2025} & PINN, LSTM-CNN, Transformer, TFT, XGBoost & Yes (PINN only; physics loss in PINN) & No & Yes (SHAP, feature importance) & No \\
\textbf{This work} & PIT\_Wind, Baseline Transformer & Yes (physics-informed loss with ideal gas law for density consistency, and dynamic C\textsubscript{p} constraint in Transformer) & Yes (Shapiro-Wilk, Wilcoxon, Kruskal-Wallis) & Yes (SHAP) & Yes (Train on Turbine 2; Test on Turbine 6) \\
\end{longtable}
\endgroup

Early contributions such as Raissi et al. (2019) established the foundation of PINNs by embedding PDE-based physical constraints into neural architectures, although their validation was confined to simulated data. Zhang and Zhao (2023) expanded this idea to develop a Physics-Informed digital-twin framework integrating Navier-Stokes equations and Lidar measurements; however, their analysis remained limited to numerical experiments without cross-farm validation. Transformer-based research by Nascimento et al. (2023) introduced wavelet-augmented feature decomposition to enhance temporal pattern recognition, achieving improved short-term forecasting yet lacking explicit physical integration. Gijón et al. (2023) strengthened model reliability by constraining power, torque, and C\textsubscript{p} within the learning process, while Liu et al. (2024) incorporated analytical power expressions into a PI-RL setup to improve robustness during extreme events. Further developments by Feng et al. (2024) combined reinforcement learning with PINN structures to create unified frameworks for multi-energy systems, although most validations remained single site. Li et al. (2025) introduced frequency-domain PINNs (FD-PINN) to reconstruct 3-D wind-field dynamics, demonstrating high accuracy but significant computational demand. More recently, Welsh et al. (2025) compared hybrid DL models such as PINN, LSTM-CNN, and Transformer architectures, incorporating SHAP for explainability but lacking rigorous cross-turbine evaluation.

From the previous studies, it is evident that while PIT-Wind and Transformer-based models have advanced wind-power forecasting, few have achieved robust generalisation, statistical reliability, and interpretability across independent turbine datasets. In contrast, the proposed PIT-Wind framework introduces key novelties. It performs cross-turbine validation, training on one turbine and testing on another to assess true model generalisability under varying operational conditions. The model integrates a physics-informed loss combining the wind-power equation with ideal-gas consistency, ensuring physically coherent predictions. To reinforce the statistical soundness of the results, non-parametric significance tests including Shapiro-Wilk, Wilcoxon, and Kruskal-Wallis are employed for rigorous model comparison. Furthermore, SHAP-based explainable-AI analysis is used to reveal the contribution of key meteorological and turbine parameters, enhancing transparency and interpretability. Finally, 95\% CIs and PIs are incorporated to quantify forecast uncertainty, thereby improving robustness, trustworthiness, and practical reliability for real-world wind-power forecasting applications.

\subsection{Research Gaps}

While the SoTA has made considerable progress in PI-DL for wind power forecasting, key gaps remain including limited cross-site validation, physics integration, insufficient model comparison and statistical rigor, and inadequate interpretability (see Sections 2.1--2.4 above). These gaps are summarized below:

\begin{enumerate}
\def\labelenumi{\arabic{enumi}.}
\item
  Previous studies often incorporate physical information only after model training or as auxiliary constraints rather than embedding governing equations directly into the learning process, limiting true physical consistency.
\item
  Most validations are restricted to single turbines or same-farm datasets, offering limited evidence of model generalisability across different operational environments.
\item
  Comparative evaluations are frequently narrow in scope, involving few baseline models and limited performance metrics, which reduces statistical robustness.
\item
  Existing research rarely applies rigorous statistical significance testing, relying mainly on standard error metrics without assessing the reliability of reported improvements.
\item
  Model interpretability remains inadequate, as few studies analyse how physical or meteorological variables influence predictions in a transparent and explainable manner.
\item
  Uncertainty quantification is also underexplored, with limited consideration of confidence or prediction intervals that could enhance the trustworthiness of physics-informed forecasting models.
\end{enumerate}

To address these identified gaps, this work develops a PIT-Wind designed to integrate domain physics directly into the DL process.

\begin{enumerate}
\def\labelenumi{\arabic{enumi}.}
\item
  Development of PIT-Wind model explicitly embeds the fundamental wind-power equation into its loss function through a data-driven power-coefficient formulation, ensuring that physical consistency is preserved throughout the entire training process rather than being added only after model development.
\item
  Our evaluation method involves training all models on one wind turbine and testing on an entirely independent turbine, providing a rigorous assessment of model transferability and generalisability across distinct operational environments.
\item
  We conduct an in-depth performance assessment using multiple statistical metrics, including MAE, MSE, and R\textsuperscript{2}, over a 6-hour prediction horizon. The superiority of the PIT-Wind is statistically validated using the Wilcoxon signed-rank and Kruskal-Wallis tests, confirming significant improvements over the standard Transformer baseline.
\item
  Model transparency and physical relevance are further examined using SHAP analysis. The analysis confirms that the PIT-Wind prioritises key features such as wind speed, rotor speed, and ambient temperature, aligning with established wind power generation physics.
\item
  To enhance model reliability and interpret predictive uncertainty, 95\% confidence and prediction intervals were computed post-training using a residual-based quantile analysis. This approach quantifies uncertainty, offering a practical measure of the trustworthiness and robustness of the forecasting outcomes.
\end{enumerate}

By integrating these key aspects, the PIT-Wind sets a new setup for reliable and explainable wind power forecasting, helping to support more resilient and data-driven renewable energy systems.

\section{Methodology}

This study introduces a PIT-Wind that embeds core physical principles directly into a DL framework to achieve physically consistent and interpretable predictions. The model leverages the Transformer framework of Nascimento et al. (2023), known for its capacity to capture long-range temporal dependencies, and extends it by integrating the wind-power equation and ideal gas law within its learning process. This coupling ensures that the predicted power, wind speed, and air density remain physically coherent, addressing the limitations of conventional data-driven models that often ignore thermodynamic consistency. Unlike typical forecasting models trained solely on empirical data, the PIT-Wind introduces a physics-informed loss function that enforces two domain constraints:

\begin{enumerate}
\def\labelenumi{\alph{enumi}.}
\item
  Wind-power equation linking predicted power to wind speed, air density, and data-driven power coefficient.
\item
  Ideal gas law ensuring air-density predictions are consistent with ambient temperature and surface pressure.
\end{enumerate}

Together, these constraints guide the learning process toward physically meaningful solutions, improving both generalisability and interpretability.

\subsection{Baseline Transformer Architecture}

The Transformer architecture leverages self-attention mechanisms to capture long-range dependencies and complex temporal patterns in sequential data, making it highly suitable for multi-step wind power forecasting. In this work, the baseline Transformer is implemented to predict wind power, wind speed, and air density over a 6-hour forecast horizon using a sequence-to-sequence learning approach. The model architecture includes an input embedding layer, positional encoding, multi-head self-attention, and feed-forward layers, concluding with a fully connected output module. The model is trained using the Adam optimizer and MSE loss, with early stopping and learning rate scheduling to prevent overfitting. The final regression head produces multi-horizon outputs consisting of predicted power, wind speed, and air density values. Model performance is evaluated using standard metrics on the test set, ensuring robustness through cross-turbine validation. Training efficiency and predictive accuracy across the 6-hour horizon are assessed using loss curves and multi-step prediction plots, providing a rigorous setup for comparison with advanced models. In wind power forecasting, the fundamental relationship is described by the wind power in equation~\eqref{eq:1} (Gijón et al., 2023) and ideal gas equation~\eqref{eq:2} (Woody et al., 2013) is given by:

\begin{equation}
P = \ \frac{1}{2}\rho AC_{p}v^{3}
\label{eq:1}
\end{equation}
\begin{equation}
\rho_{ideal} = \ \frac{p}{RT}
\label{eq:2}
\end{equation}

Where:

\begin{itemize}
\item
  \emph{P} represents power output in watts,
\item
  \(\rho\) is air density in kg/m\textsuperscript{3},
\item
  \emph{A} is the swept area of the turbine blades (A=6720 m\textsuperscript{2}),
\item
  \(C_{p}\) is the power coefficient,
\item
  \(v\) is wind speed in m/s,
\item
  \(\rho_{ideal}\) air density implied by the ideal-gas law from the inputs,
\item
  \(p\) is the surface pressure Pascals (pa),
\item
  \(T\) is the temperature in kelvin (K) and
\item
  \(R\) specific gas constant for dry air (R= 287.05J kg\textsuperscript{-1} K\textsuperscript{-1}).
\end{itemize}

The integration of these principles ensures physically realistic predictions while improving model performance. The Transformer architecture models input sequences using a series of self-attention and feed-forward operations (Vaswani et al., 2017). Given an input sequence \(X \in \mathbb{R}^{T \times d_{in}}\), the model first applies a linear embedding and positional encoding to each input vector. The self-attention mechanism computes a context-aware representation as follows:

\begin{equation}
Attention(Q,K,V) = \ softmax\left( \frac{{QK}^{T}}{\sqrt{d_{k}}} \right)V
\label{eq:3}
\end{equation}

Where:

\begin{itemize}
\item
  \(T\) is the number of time steps in the sequence,
\item
  \(d_{in}\) is the number of features (input dimension) at each time step,
\item
  \(Q = XW^{Q}\) (queries),
\item
  \(K = XW^{K}\) (keys),
\item
  \(V = XW^{V}\) (values),
\item
  \(W^{Q}\), \(W^{k}\), \(W^{V}\) are projection matrices,
\item
  \(d_{k}\) is the dimensionality of the keys.
\end{itemize}

The output of the multi-head attention is passed through a feed-forward layer:

\begin{equation}
FFN(x) = \max\left( 0,xW_{1} + b_{1} \right)W_{2} + b_{2}
\label{eq:4}
\end{equation}

Where:

\begin{itemize}
\item
  \(W_{1}\), \(W_{2}\) are weights,
\item
  \(b_{1}\), \(b_{2}\) are biases,
\end{itemize}

The final layer produces predictions for each forecast horizon.

For multi-step forecasting with horizon \(h\) and \(d_{y}\) outputs (e.g., wind power, wind speed, air density), the model outputs:

\begin{equation}
\left\lbrack {\widehat{P}}_{i,t},{\widehat{v}}_{i,t},\ {\widehat{\rho}}_{i,t} \right\rbrack \in \mathbb{R}^{h \times d_{y}}
\label{eq:5}
\end{equation}

The model is trained with a power-only MSE for the data term (adapted from the multi-output MSE in Svetunkov et al., 2023), while wind speed and density are enforced via physics-based penalty terms (\(\mathcal{L}_{physics}\ and\ \ \mathcal{L}_{p}\)).

\begin{equation}
\mathcal{L}_{MSE} = \ \frac{1}{Nh}\sum_{i = 1}^{N}{\sum_{t = 1}^{h}{\sum_{j = 1}^{d_{y}}{\delta_{j}{({\widehat{P}}_{i,t,j}\  - \ P_{i,t,j}^{actual})}^{2}}}}
\label{eq:6}
\end{equation}

Where:

\begin{itemize}
\item
  \(N\) = Number of sequences in the batch/set used for the loss (batch size during training; full set when evaluating),
\end{itemize}

\begin{itemize}
\item
  \(h\) = Prediction horizon (e.g., 6 hours ahead),
\item
  \(d_{y}\) = Number of output variables (e.g., wind power, wind speed, air density),
\item
  \(\delta_{j}\) \(= \left\{ \begin{aligned}
  1,\ \  & if\ j = 1(i.e.,\ for\ wind\ power\ variable)\  \\
  0,\ \  & if\ j \neq 1(i.e.,\ for\ wind\ speed\ and\ air\ density\ variables)
  \end{aligned} \right.\ \ \)
\item
  \({\widehat{P}}_{i,t,j}\) = Model predicted power forecast for sample \(i\), at horizon \(t\), output variable \(j\),
\item
  \(P_{i,t,j}^{actual}\) = Corresponding ground truth power.

\end{itemize}

\subsection{Physics-Informed Transformer Wind Architecture}

Building on the baseline Transformer, PIT-Wind incorporates the governing equations (1-2) into a loss function that couples data fidelity with physical constraints. A data-driven power coefficient is interpolated from the training data and embedded within the loss to enforce consistency with the wind-power equation, while the ideal-gas law relates air density to temperature and pressure to maintain thermodynamic realism (Raissi et al., 2019; Kindner et al., 2025). During training, only the power output is directly supervised using the MSE term, whereas wind speed and air-density predictions are indirectly constrained through the physics-based penalties.

The physics-based loss and ideal gas loss term are given by:

\begin{equation}
\mathcal{L}_{physics} = \frac{1}{Nh}\sum_{i = 1}^{N}{\sum_{t = 1}^{h}{(\ P_{i,t}^{actual} - P_{i,t}^{phys}\ )}^{2}}
\label{eq:7}
\end{equation}
\begin{equation}
P_{i,t}^{phys} = \ \frac{1}{2}{\widehat{\rho}}_{i,t}AC_{p}({\widehat{v}}_{i,t}){\widehat{v}}_{i,t}^{3}
\label{eq:8}
\end{equation}
\begin{equation}
\mathcal{L}_{p} = \frac{1}{Nh}\sum_{i = 1}^{N}{\sum_{t = 1}^{h}{({\widehat{\rho}}_{i,t}\  - \rho_{ideal,i,t}\ )}^{2}}
\label{eq:9}
\end{equation}

Where \({\widehat{v}}_{i,t}\) and \({\widehat{\rho}}_{i,t}\) are model-predicted speed and air density for sample \(i\), at horizon \(t\) respectively. \(P_{i,t}^{phys}\) is computed from the equation~\eqref{eq:1}, using model predictions and from equation~\eqref{eq:2} for ideal gas term. This composite loss encourages the PIT-Wind to provide multi-step (6-hour ahead) forecasts that are both data-driven and physically consistent, ensuring that predicted wind power, wind speed, and air density respect the underlying wind power equation. The total training objective therefore combines the three components:

\begin{equation}
\mathcal{L}_{PI} = {\alpha\mathcal{L}}_{MSE} + {\beta\mathcal{L}}_{physics} + \ \gamma\mathcal{L}_{p}
\label{eq:10}
\end{equation}

where \(\alpha\), \(\beta\) and \(\gamma\ \) are hyperparameters balancing the contribution of each term, \(\mathcal{L}_{MSE}\) is a power-only data-fit loss, \(\mathcal{L}_{physics}\) penalizes violations of the physical constraints and \(\mathcal{L}_{p}\) is the ideal-gas consistency term that penalizes the difference between the model-predicted air density and the density implied by surface pressure and temperature via the ideal-gas law.

Where:

\begin{itemize}
\item
  \(\mathcal{L}_{MSE}\) = MSE loss from equation~\eqref{eq:6},
\item
  \(\mathcal{L}_{physics}\) = Penalizes deviations between the models predicted power and power computed using the wind power equation~\eqref{eq:1} based on the models own predictions for \(\nu\), \(\rho\) and \(C_{p}\),
\item
  \(\mathcal{L}_{p}\) = enforces the ideal-gas consistency term from equation~\eqref{eq:2},
\item
  \(\alpha\), \(\beta\), \(\gamma\) = weighting parameters balancing data fit and physical consistency.
\end{itemize}

\begin{figure}[htbp]
\centering
\includegraphics[width=0.968\linewidth,height=.72\textheight,keepaspectratio]{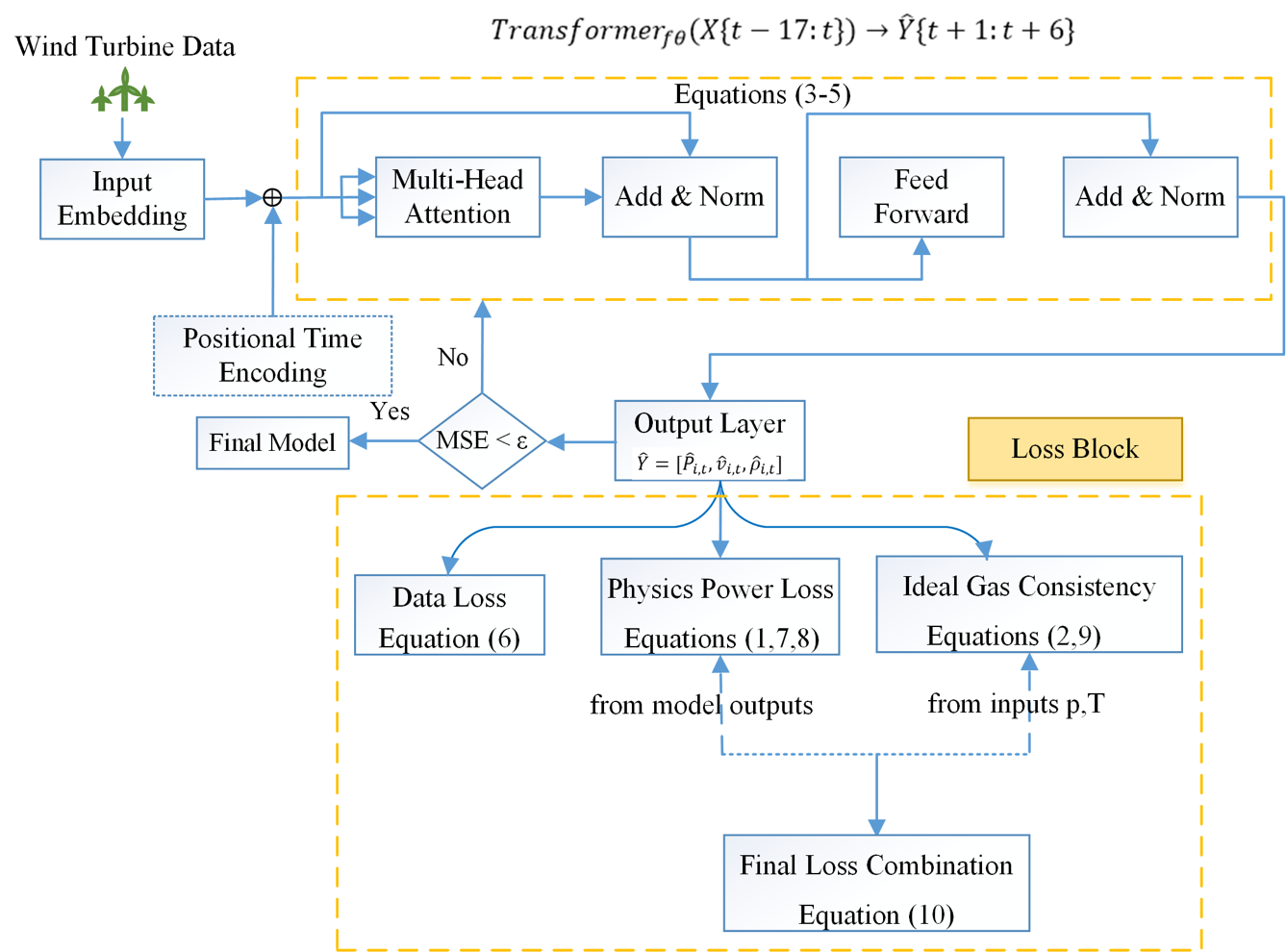}
\caption{Schematic representation of the baseline transformer and PIT-Wind architectures with added physics terms}\label{fig:3}
\end{figure}

The diagram illustrates in Figure~\ref{fig:3}, a PINN architecture for modeling physical systems. The transformer network takes historical data \(X\{ t - 17:t\}\) as input and predicts future values \(\widehat{Y}\{ t + 1:t + 6\}\), with the network\textquotesingle s predictions being constrained by multiple loss functions. The key innovation shown is the composite loss function \(\mathcal{L}_{PI}\) that combines three components: \({\alpha\mathcal{L}}_{MSE}\) (standard prediction error), \({\beta\mathcal{L}}_{physics}\) (ensuring predictions obey physical laws like the ideal gas law equation~\eqref{eq:2}, and \(\gamma\mathcal{L}_{p}\) (penalizing deviations from expected physical relationships). This multi-objective training approach forces the neural network to not only fit the data accurately but also respect underlying physical principles, making it particularly valuable for scientific modeling where predictions must be both accurate and physically consistent. The iterative training process continues until the MSE falls below a threshold \ensuremath{\epsilon}, ensuring the final model balances data faithfully with physical realism.

\subsection{The Case Study}

This work is designed as a methodological extension and case alignment with Nascimento et al. (2023). While previous work employed a Transformer-based framework with wavelet decomposition for wind-speed forecasting, our study advances this foundation toward wind-power forecasting by embedding explicit physical constraints within the learning process. In contrast to their feature-engineering approach, the proposed PIT-Wind incorporates the wind-power equation and the ideal-gas law directly into the loss function, ensuring physical coherence throughout training. Moreover, we perform a more demanding cross-turbine generalisation test, training on one Turbine and evaluating on an independent Turbine to better represent real-world operational transferability. These extensions position the present work as a focused case study building upon, yet conceptually distinct from the previous work.

\subsection{Data Description}

The datasets utilised in this research are sourced from the open-access Kelmarsh wind farm SCADA (Plumley, 2022) and ERA5 meteorological database, encompassing over five years of operational data. Measurements were collected at hourly intervals from two turbines, Turbine 2 and Turbine 6 providing a comprehensive record of both meteorological and turbine-specific variables relevant to wind energy prediction. Turbine 2 and Turbine 6 datasets share similar structure, but capture operational variability needed for assessing cross-turbine generalisation. Table~\ref{tab:2} summarises the feature ranges for both turbines.

\begingroup
\small
\setlength{\tabcolsep}{3pt}
\renewcommand{\arraystretch}{1.15}
\begin{longtable}[]{@{}
  >{\raggedright\arraybackslash}p{(\columnwidth - 4\tabcolsep) * \real{0.4545}}
  >{\raggedright\arraybackslash}p{(\columnwidth - 4\tabcolsep) * \real{0.2727}}
  >{\raggedright\arraybackslash}p{(\columnwidth - 4\tabcolsep) * \real{0.2728}}@{}}
\caption{Dataset (Turbine 2 \& Turbine 6) description for wind power forecasting}\label{tab:2} \\
\toprule
\textbf{Feature} & \textbf{Turbine 2 value range} & \textbf{Turbine 6 value range} \\
\midrule
\endfirsthead
\toprule
\textbf{Feature} & \textbf{Turbine 2 value range} & \textbf{Turbine 6 value range} \\
\midrule
\endhead
\bottomrule
\endlastfoot
u\_m/s (wind speed east to west) & -15.69 -- 23.44 & -15.69 -- 23.44 \\
v\_m/s (wind speed north to south) & -15.06 -- 20.75 & -15.06 -- 20.75 \\
Temperature (Ambient temperature in k) & 265.86 -- 309.06 & 265.86 -- 309.06 \\
Sur\_pres\_pa (Surface pressure in Pa) & 95606.94 -- 103373.72 & 95606.94 -- 103373.72 \\
Wind speed in m/s & 0.06 -- 24.11 & 0.06 -- 24.11 \\
Rho\_kgm-3 (Air density in kg/m\textsuperscript{3}) & 1.11 -- 1.32 & 1.11 -- 1.32 \\
Wind Speed (Hourly, SCADA) & 0.15 -- 22.64 & 0.15 -- 21.41 \\
Ambient temperature (Hourly, SCADA) & -3.96 -- 42.45 & -2.74 -- 43.66 \\
Rotor speed (Hourly, SCADA) in RPM & 0.00 -- 15.24 & 0.00 -- 15.23 \\
Power (Hourly, SCADA) in kW & -10.51 -- 2063.22 & -10.99 -- 2061.13 \\
\end{longtable}
\endgroup

\begin{figure}[htbp]
\centering
\includegraphics[width=0.790\linewidth,height=.72\textheight,keepaspectratio]{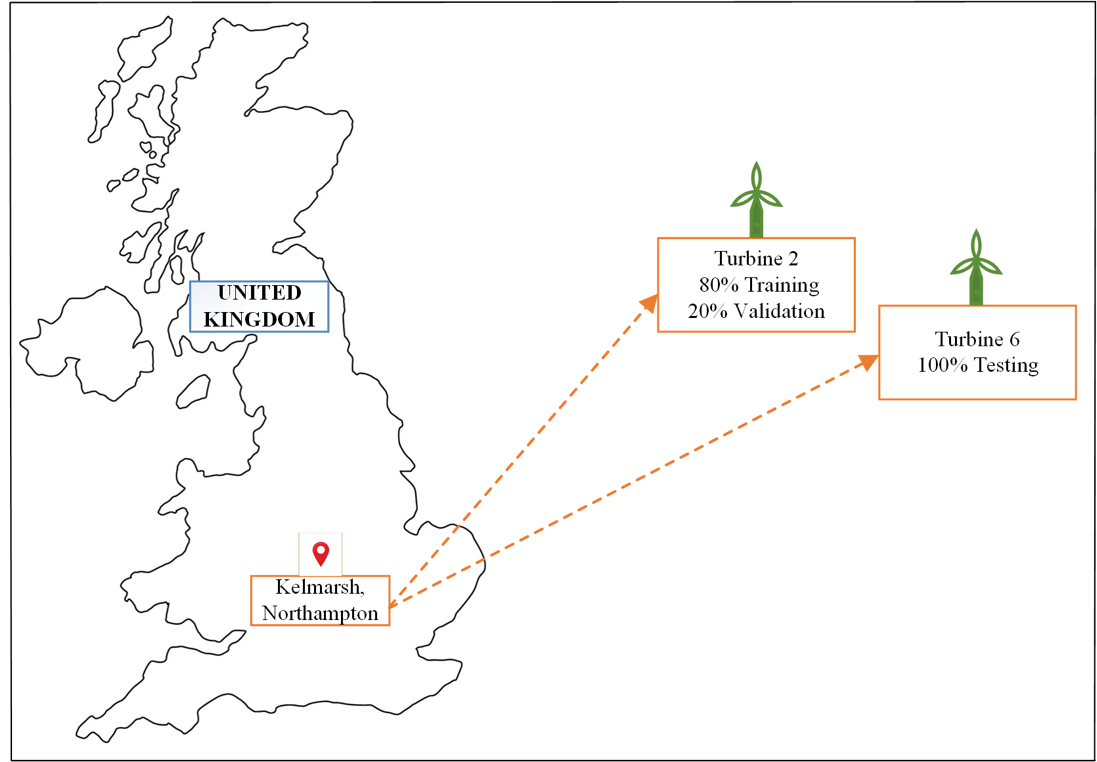}
\caption{Kelmarsh wind farm layout for turbine 2 and turbine 6 is spatially separated to support cross-turbine generalisation.}\label{fig:4}
\end{figure}

The spatial arrangement of the two turbines used in this study is illustrated in Figure~\ref{fig:4}. Turbine 2 was dedicated to model development (training and validation), while Turbine 6, located in a distinct area of the wind farm, was exclusively employed for out-of-sample testing. This setup ensures that evaluation is performed on an operationally independent turbine, providing a realistic measure of model generalisability.

\begin{figure}[htbp]
\centering
\includegraphics[width=0.663\linewidth,height=.72\textheight,keepaspectratio]{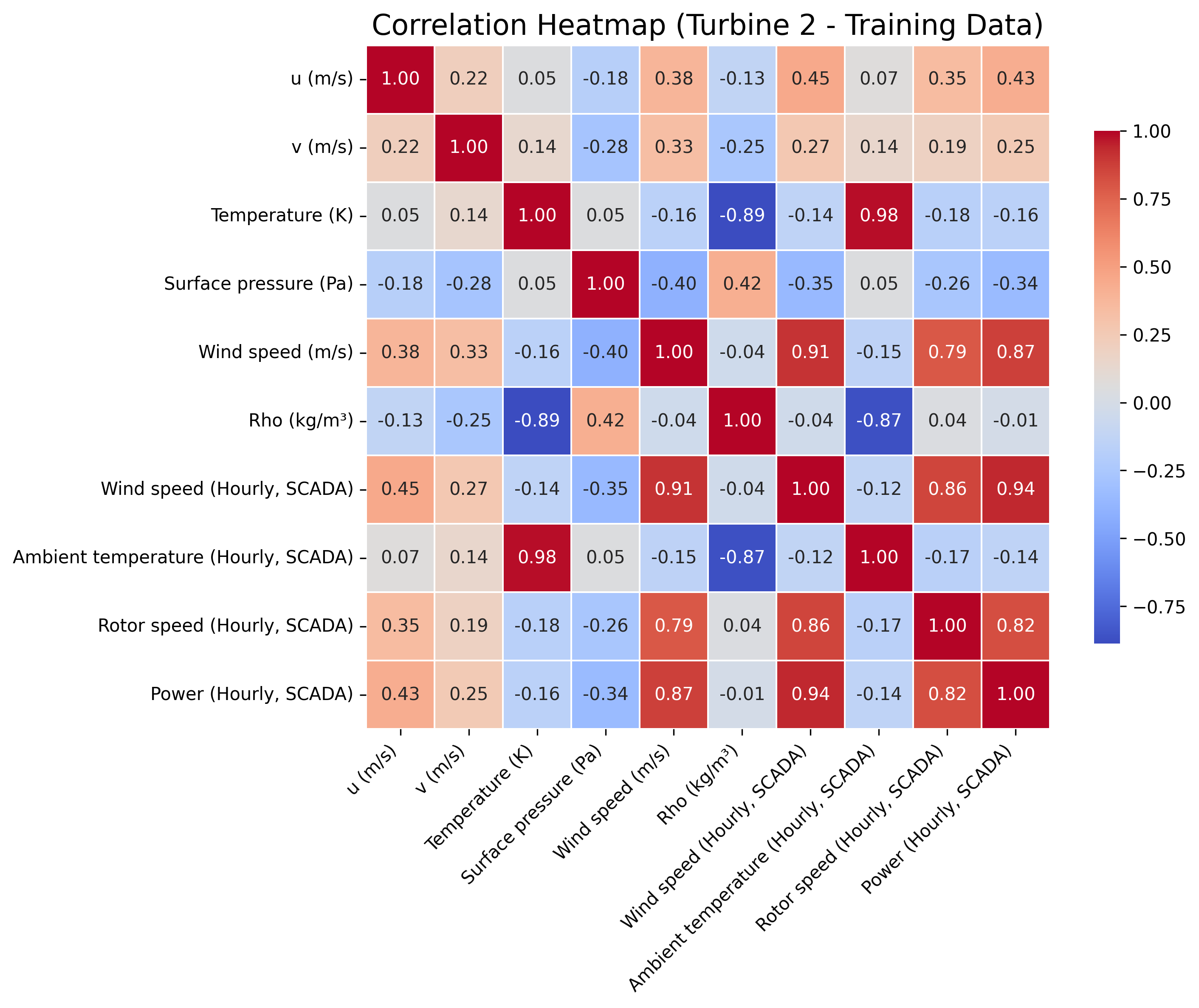}
\caption{Correlation Heatmap of Input Features for Turbine 2 (Training/Validation Dataset)}\label{fig:5}
\end{figure}

\begin{figure}[htbp]
\centering
\includegraphics[width=0.654\linewidth,height=.72\textheight,keepaspectratio]{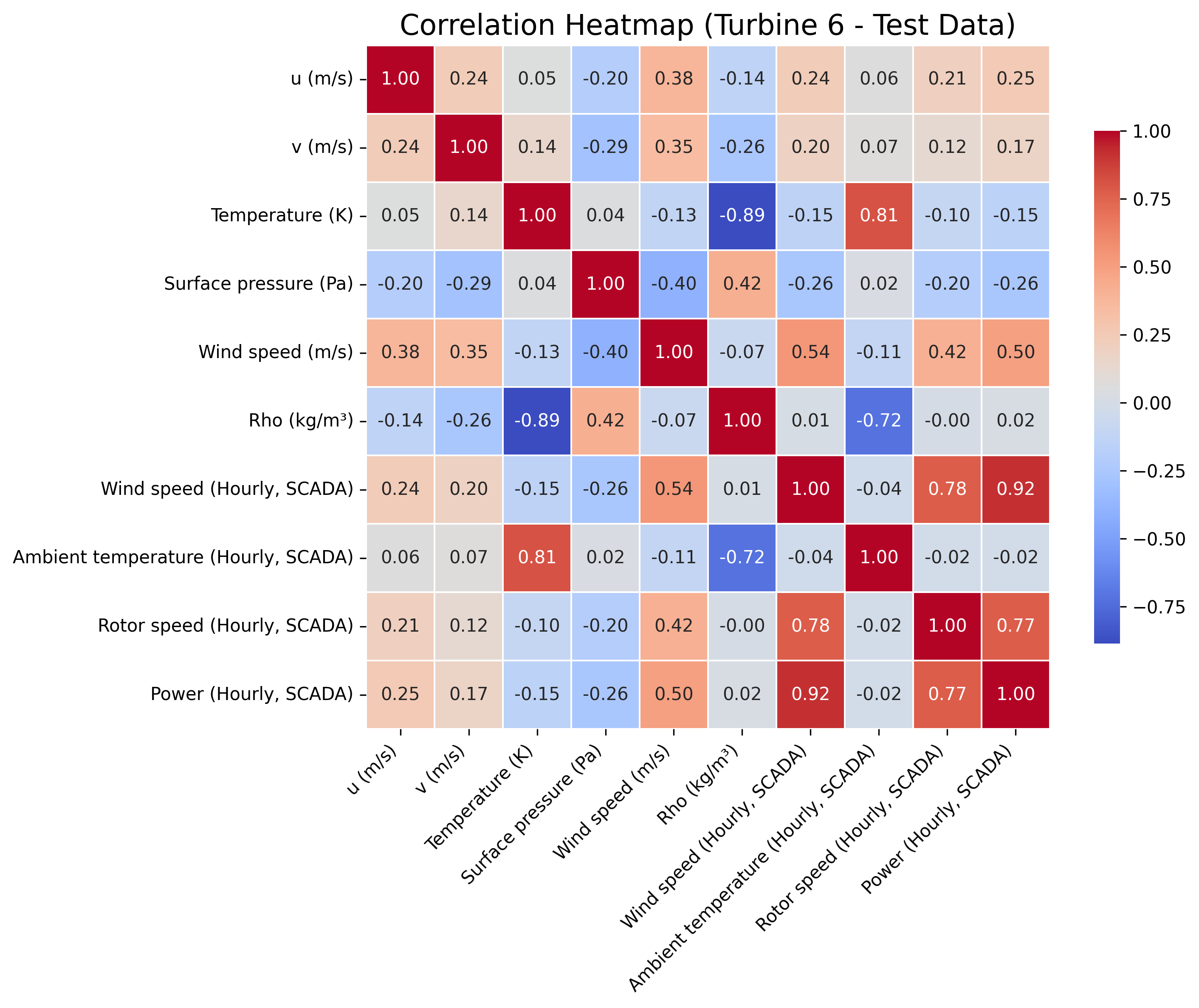}
\caption{Correlation Heatmap of Input Features for Turbine 6 (Testing Dataset)}\label{fig:6}
\end{figure}

To further understand the relationships between key variables in the wind power forecasting dataset, a correlation heatmap was generated for Turbine 2 (training/validation set), as shown in Figure~\ref{fig:5}. This visualisation provides a comprehensive overview of how input features relate to the predicted wind power output, highlighting the variables most strongly associated with wind power. Notably, wind speed and rotor speed (Hourly, SCADA)) exhibit the highest positive correlations with wind power, which is fully consistent with fundamental wind energy physics. Additional features, such as ambient temperature and surface pressure, also demonstrate moderate associations, reflecting their secondary effects on turbine efficiency and performance. The presence of these physically meaningful correlations reinforces the dataset\textquotesingle s integrity and supports its suitability for physics-informed machine learning approaches. A similar correlation pattern was observed for the Turbine 6 (testing) dataset Figure~\ref{fig:6}. confirming the consistency and generalisability of inter-feature relationships across turbines. This correlation analysis not only guides robust feature selection but also provides valuable interpretative context for subsequent model evaluation and SHAP analysis.

\subsection{Hyperparameter Tuning}

The hyperparameters for the Transformer architecture including model dimensionality, number of attention heads, key/value dimensions, hidden layer size, learning rate, dropout, and regularization were optimised using the Optuna framework (Akiba et al., 2019). After extensive Optuna-based tuning, the configuration that achieved the best validation performance was selected and applied to both the baseline Transformer and the PIT-Wind, as summarised in Table~\ref{tab:3}. For a fair comparison, both models share identical architecture, data preprocessing, and training procedures; the only difference is the loss function, the PIT-Wind incorporates a physics-informed loss enforcing consistency with the wind power equation and ideal gas law, whereas the baseline Transformer uses standard MSE loss. This controlled setup ensures that any observed differences in performance are attributable solely to the introduction of physics-informed learning.

\begingroup
\scriptsize
\setlength{\tabcolsep}{2pt}
\renewcommand{\arraystretch}{1.1}
\begin{longtable}[]{@{}
  >{\raggedright\arraybackslash}p{(\columnwidth - 16\tabcolsep) * \real{0.1164}}
  >{\raggedright\arraybackslash}p{(\columnwidth - 16\tabcolsep) * \real{0.1039}}
  >{\raggedright\arraybackslash}p{(\columnwidth - 16\tabcolsep) * \real{0.1169}}
  >{\raggedright\arraybackslash}p{(\columnwidth - 16\tabcolsep) * \real{0.1562}}
  >{\raggedright\arraybackslash}p{(\columnwidth - 16\tabcolsep) * \real{0.1295}}
  >{\raggedright\arraybackslash}p{(\columnwidth - 16\tabcolsep) * \real{0.1039}}
  >{\raggedright\arraybackslash}p{(\columnwidth - 16\tabcolsep) * \real{0.0910}}
  >{\raggedright\arraybackslash}p{(\columnwidth - 16\tabcolsep) * \real{0.0779}}
  >{\raggedright\arraybackslash}p{(\columnwidth - 16\tabcolsep) * \real{0.1044}}@{}}
\caption{Detailed architectural and training hyperparameters for baseline transformer and PIT-Wind models}\label{tab:3} \\
\toprule
\textbf{Model} & \textbf{Learning Rate} & \textbf{Embedding Dim (d\_\allowbreak model)} & \textbf{Heads (n\_\allowbreak head)/ Hidden Units (d\_\allowbreak inner)} & \textbf{Key/Value Dim (d\_k/d\_v)} & \textbf{Optimiser/\allowbreak Batch size} & \textbf{Dropout} & \textbf{Epochs} & \textbf{Physics-\allowbreak Informed Loss} \\
\midrule
\endfirsthead
\toprule
\textbf{Model} & \textbf{Learning Rate} & \textbf{Embedding Dim (d\_\allowbreak model)} & \textbf{Heads (n\_\allowbreak head)/ Hidden Units (d\_\allowbreak inner)} & \textbf{Key/Value Dim (d\_k/d\_v)} & \textbf{Optimiser/\allowbreak Batch size} & \textbf{Dropout} & \textbf{Epochs} & \textbf{Physics-\allowbreak Informed Loss} \\
\midrule
\endhead
\bottomrule
\endlastfoot
Transformer & 0.0001 & 64 & 2/192 & 8/8 & Adam/32 & 0.3 & 100 & No \\
PIT-Wind & 0.0001 & 64 & 2/192 & 8/8 & Adam/32 & 0.3 & 100 & Yes \\
\end{longtable}
\endgroup

\subsection{Evaluation Metrics and Explainability}

The evaluation of both the baseline Transformer and PIT-Wind models was conducted using established regression metrics alongside explainability analysis to ensure transparency and physical consistency. Explainability is crucial for validating that model predictions are aligned with known physical principles and for identifying the most influential features affecting wind power forecasting performance. SHAP analysis was employed to interpret model outputs, providing insight into feature contributions, and supporting trustworthy deployment of AI-models.

\subsubsection{R-Square}
R-squared, often denoted as R\textsuperscript{2}, measures the proportion of variance in the dependent variable that can be predicted from the independent variables. It evaluates how well a regression model captures the variability in the observed data. R\textsuperscript{2} values range between 0 (no explanatory power) and 1 (perfect prediction), with higher values indicating a better fit. In this study, Equation~\eqref{eq:11} follows the definitions provided by Baseer et al. (2025) Equations (12-15) and Nascimento et al. (2023) as primary evaluation metrics.

\begin{equation}
R^{2} = \ 1 - \ \frac{\sum_{i = 1}^{n}{(y_{i} - y_{i}^{!})}}{\sum_{i = 1}^{n}{(y_{i} - \overline{y})}^{2}}
\label{eq:11}
\end{equation}

\subsubsection{Mean Square Error}
MSE quantifies the average of the squared differences between the model's predictions and the true observed values. This metric accentuates larger errors due to the squaring term, making it particularly sensitive to outliers. Lower MSE values signal improved model accuracy. While its interpretation can be affected by squared units, MSE remains essential for comparing predictive performance in machine learning.

\begin{equation}
MSE = \ \ \ \frac{1}{n}\sum_{i = 1}^{n}{(y_{i} - y_{i}^{!})}^{2}
\label{eq:12}
\end{equation}

\subsubsection{Normalised Square Error}
NMSE extends MSE by scaling it according to the variance of the target data, allowing for meaningful comparison across datasets or models with different scales. A lower NMSE value indicates that the model predictions closely follow the variability inherent in the actual data.

\begin{equation}
NMSE = \ \frac{\frac{1}{n}\sum_{i = 1}^{n}{(y_{i} - y_{i}^{!})}^{2}}{var(y)}
\label{eq:13}
\end{equation}

\subsubsection{Mean Absolute Error}
MAE provides the average magnitude of errors between predicted and observed values, without considering their direction. Unlike MSE, MAE treats all deviations equally and is less sensitive to extreme values. As it shares the same units as the dependent variable, MAE offers a straightforward and interpretable measure of prediction accuracy.

\begin{equation}
MAE = \ \ \ \frac{1}{n}\sum_{i = 1}^{n}\left| y_{i} - y_{i}^{!} \right|
\label{eq:14}
\end{equation}

\subsubsection{Pearson Coefficient Correlation}
The \(\rho(\mathcal{r)}\) is a statistical measure that quantifies the strength and direction of a linear relationship between predicted and actual values. The coefficient ranges from -1 to 1, where 1 reflects perfect positive correlation, 0 denotes no linear association, and -1 signifies perfect negative correlation. Higher absolute values of \(\rho(\mathcal{r)}\) indicate that the model predictions better capture the underlying trend of the observed data.

\begin{equation}
\rho(\mathcal{r) = \ }\frac{\sum_{i = 1}^{n}{(y_{i} - \overline{y})(y_{i}^{!} - \overline{y^{!}})}}{\sqrt{var(y)var(y^{!})}}
\label{eq:15}
\end{equation}

\subsubsection{Fraction of Predictions within a Factor of Two}
Fac2 is the fraction of predictions that fall within a factor of two of the observed values. According to the notation of the Iverson bracket, the bracket returns 1 if the condition is true and 0 otherwise (Chang and Hanna, 2004).

\begin{equation}
Fac2 = \ \ \ \frac{\sum_{i = 1}^{n}\left\lbrack 0.5 \leq \frac{y_{i}}{y_{i}^{!}} \leq 2.0 \right\rbrack}{N}
\label{eq:16}
\end{equation}

\subsubsection{Root Mean Squared Error}
RMSE is a widely used metric that provides an interpretable measure of the average magnitude of the error, expressed in the same units as the original variable. It is defined as the square root of the MSE, Equations (17-19) (Ahmadian et al., 2022).

\begin{equation}
RMSE = \ \ \ \sqrt{\frac{1}{n}\sum_{i = 1}^{n}{(y_{i} - y_{i}^{!})}^{2}}
\label{eq:17}
\end{equation}

\subsubsection{Normalized Mean Absolute Error}
NMAE is a normalized version of the MAE, making it unitless and suitable for comparing errors across datasets with different scales. It quantifies the average magnitude of errors in predictions, normalized by the mean or range of the observed values.

\begin{equation}
NMAE = \ \ \ \frac{1}{n}\sum_{i = 1}^{n}\frac{\left| y_{i} - y_{i}^{!} \right|}{\overline{y}}
\label{eq:18}
\end{equation}

\subsubsection{Kendall's Tau (\texorpdfstring{$\tau$}{tau})} It is a non-parametric statistic that measures the ordinal association between two variables. It quantifies the strength and direction of the relationship by considering the number of concordant and discordant pairs in the data. A value close to 1 indicates strong agreement (monotonic relationship), while a value near -1 indicates strong disagreement.

\begin{equation}
\tau = \ \ \ \frac{\sum_{i = 1}^{n - 1}{\sum_{j = i + 1}^{n}{sign\left\lbrack {(y}_{i} - y_{j})(y_{i}^{!} - y_{j}^{!}) \right\rbrack}}}{\frac{n(n - 1)}{2}}
\label{eq:19}
\end{equation}

From the above Equations (16-19), where \ensuremath{n} is the total number of samples; \(y_{i}\) and \(y_{i}^{!}\) are the observed and predicted values for the \emph{i\textsuperscript{th}} sample respectively; \(\overline{y}\) and \(\overline{y^{!}}\) Denote the mean of observed and predicted values; \(var(y)\) is the variance of observed values; and \(sign(x)\) is the sign function, returning +1,0, or -1 as per the value of \(x\). The double summation in Equation~\eqref{eq:19} is taken over all unique pairs (\emph{i, j}) such that \emph{i \textless{} j}.

\subsection{Shapiro-Wilk Test}

The Shapiro-Wilk test was used in this study to check if the residuals or model predictions follow a normal distribution. This method is especially effective for datasets that are small to medium in size and is widely regarded as a reliable approach for assessing normality (Souza et al., 2023). Under the test's framework, the null hypothesis (H\textsubscript{0}) assumes that the data are normally distributed, while the alternative hypothesis (H\textsubscript{1}) suggests a deviation from normality. If the resulting p-value is less than the chosen significance threshold (\ensuremath{\alpha} = 0.05), the null hypothesis is rejected, indicating that the data do not follow a normal distribution. In our analysis, we applied the Shapiro-Wilk test to the predictions of both models to guide the selection of appropriate statistical tests for further comparisons. The results of this assessment are summarised in Table~\ref{tab:5}. in the Results section. Since the test indicated that the data were not normally distributed, we proceeded with non-parametric statistical tests specifically the Kruskal-Wallis and Wilcoxon Signed-Rank tests to compare model performance.

\subsection{Kruskal-Wallis Test}

The Kruskal-Wallis test, a non-parametric statistical approach, was used in this study to compare the forecasting performance of different models when the assumption of normality was not met (Ates et al., 2023). Following the results of the Shapiro-Wilk test, which indicated that the residuals and predictions were not normally distributed, the Kruskal-Wallis test was applied to assess whether there were significant differences in wind power prediction accuracy among the evaluated models. Details of the test outcomes including the H-statistic and associated p-value are reported in the Results section. As the Kruskal-Wallis test identified statistically significant differences between models, further pairwise comparisons were conducted using the Wilcoxon Signed-Rank Test to pinpoint which specific models exhibited significant performance differences.

\subsection{Wilcoxon-Signed Ranked Test}

The Wilcoxon Signed-Rank Test was employed to determine whether the observed differences in model performance were statistically significant. As highlighted by Galvão et al. (2022), this non-parametric test is particularly appropriate for comparing two paired sets of predictions, such as those produced by different forecasting models on the same dataset. For our analysis, we set the significance level at 0.05. The H\textsubscript{0} states that there is no meaningful difference between the paired predictions. If the resulting p-value \ensuremath{\leq} 0.05, we rejected the null hypothesis, indicating a statistically significant difference between the models. Conversely, if the p-value exceeded 0.05, we could not reject the null hypothesis, suggesting that the models performed similarly. This approach allowed us to robustly assess the significance of differences in wind power forecasting performance between competing models.

\subsection{Confidence Intervals for Model Performance Metrics}

To assess the reliability and precision of model evaluations, 95\% CIs were calculated for the performance metrics MSE, MAE, NMSE, and Pearson's R for both the PIT-Wind and Transformer models. Following the resampling approach proposed by Kalibera and Jones (2020), a non-parametric bootstrapping procedure with 10,000 resamples was applied, where paired true and predicted power values were resampled with replacement across all forecast horizons. For each resample, the metrics were recalculated, and the 2.5\textsuperscript{th} and 97.5\textsuperscript{th} percentiles of the resulting empirical distributions defined the two-sided 95\% CIs. This resampling-based procedure provides robust uncertainty estimates without assuming normality and enables a clear comparison of model performance non-overlapping intervals indicate statistically distinct results, while overlapping intervals suggest comparable accuracy.

\subsection{Prediction Intervals for Forecast Uncertainty}

In addition to the CIs for performance metrics, 95\% PIs were computed to quantify the uncertainty associated with each forecast horizon, following the quantile-based procedure adopted by Nascimento et al. (2023). Using the validation dataset, model residuals were used to estimate the empirical 2.5\textsuperscript{th} and 97.5\textsuperscript{th} quantiles of prediction errors (corresponding to q = 0.95). These quantiles were then applied to the test predictions to define the two-sided 95\% prediction bounds. The coverage probability representing the proportion of true test values within the bounds was computed to assess the reliability of each model's uncertainty estimates.

\section{Results}

This section provides a detailed analysis of the performance of the baseline Transformer and the PIT-Wind models for wind power forecasting. The comparison is based on key performance metrics, including MSE, RMSE, MAE, Pearson's R, Kendall's tau, Fac2, NMSE, NMAE, and R\textsuperscript{2}.

\subsection{Performance Metrics Overview}

The PIT-wind consistently surpasses the standard Transformer across all metrics reported. These results highlight the effectiveness of integrating physical constraints within the model, leading to more accurate and dependable wind power forecasts. By embedding domain knowledge, the PIT-Wind not only reduces overall prediction errors but also delivers outputs that are physically meaningful and generalise well across different turbines. Table~\ref{tab:4}. presents a detailed breakdown of model performances, with the best metric values for each category highlighted in bold for easy comparison.

\begingroup
\scriptsize
\setlength{\tabcolsep}{2pt}
\renewcommand{\arraystretch}{1.1}
\begin{longtable}[]{@{}
  >{\raggedright\arraybackslash}p{(\columnwidth - 18\tabcolsep) * \real{0.1488}}
  >{\raggedright\arraybackslash}p{(\columnwidth - 18\tabcolsep) * \real{0.0747}}
  >{\raggedright\arraybackslash}p{(\columnwidth - 18\tabcolsep) * \real{0.0895}}
  >{\raggedright\arraybackslash}p{(\columnwidth - 18\tabcolsep) * \real{0.0896}}
  >{\raggedright\arraybackslash}p{(\columnwidth - 18\tabcolsep) * \real{0.1045}}
  >{\raggedright\arraybackslash}p{(\columnwidth - 18\tabcolsep) * \real{0.1195}}
  >{\raggedright\arraybackslash}p{(\columnwidth - 18\tabcolsep) * \real{0.0895}}
  >{\raggedright\arraybackslash}p{(\columnwidth - 18\tabcolsep) * \real{0.1046}}
  >{\raggedright\arraybackslash}p{(\columnwidth - 18\tabcolsep) * \real{0.0895}}
  >{\raggedright\arraybackslash}p{(\columnwidth - 18\tabcolsep) * \real{0.0896}}@{}}
\caption{Summarises the evaluation results for both models across multiple metrics, using data from a cross-turbine validation setup}\label{tab:4} \\
\toprule
\textbf{Model} & \textbf{MSE} & \textbf{RMSE} & \textbf{MAE} & \textbf{Pearson R} & \textbf{Kendall Tau} & \textbf{Fac2} & \textbf{NMSE} & \textbf{NMAE} & \textbf{R\textsuperscript{2}} \\
\midrule
\endfirsthead
\toprule
\textbf{Model} & \textbf{MSE} & \textbf{RMSE} & \textbf{MAE} & \textbf{Pearson R} & \textbf{Kendall Tau} & \textbf{Fac2} & \textbf{NMSE} & \textbf{NMAE} & \textbf{R\textsuperscript{2}} \\
\midrule
\endhead
\bottomrule
\endlastfoot
PIT-Wind & \textbf{159435} & \textbf{395.482} & \textbf{283.396} & \textbf{0.718} & \textbf{0.539} & \textbf{0.530} & \textbf{0.527} & \textbf{0.561} & \textbf{0.472} \\
Transformer & 165809 & 403.568 & 290.211 & 0.714 & 0.536 & 0.527 & 0.548 & 0.575 & 0.451 \\
\end{longtable}
\endgroup

The PIT-Wind achieved a lower MSE of 159435, an RMSE of 395.482, and a MAE of 283.396 on the test dataset, compared to the baseline Transformer's MSE of 165809, RMSE of 403.568, and MAE of 290.211. The PIT-Wind also reported a lower NMSE 0.527 and NMAE 0.561, as well as a higher R\textsuperscript{2} value 0.472 and a slightly better Fac2 0.530. Furthermore, the PIT-Wind produced predictions with a stronger linear Pearson's R of 0.718 and Kendall Tau 0.539. By embedding domain knowledge through the combined power equation and ideal gas law, the PIT-Wind generates forecasts that are both more accurate and more physically meaningful, enhancing its ability to generalise to unseen turbines. While these results indicate a clear numerical advantage, we next perform a rigorous statistical analysis to determine the practical and statistical significance of these improvements.

\subsection{Assessing Forecasting Horizon Performance for Each Model}

\begin{figure}[htbp]
\centering
\includegraphics[width=0.678\linewidth,height=.72\textheight,keepaspectratio]{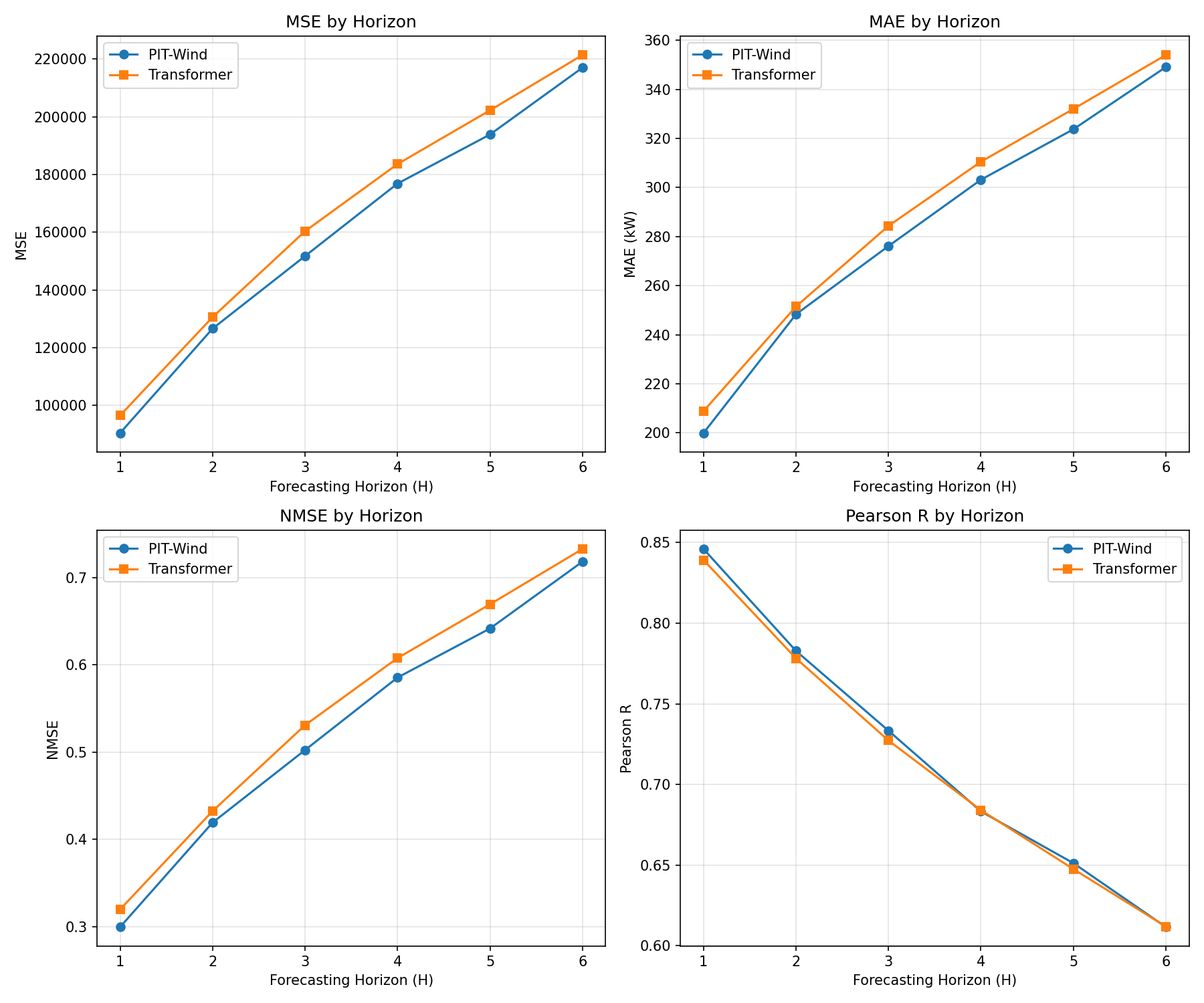}
\caption{Horizon-wise comparison of PIT-Wind and transformer models for metrics across six forecast horizons}\label{fig:7}
\end{figure}

It is also important to examine how forecasting accuracy evolves across different prediction horizons, as performance typically deteriorates with increasing lead time. Figure~\ref{fig:7} presents the average MSE, MAE, NMSE, and Pearson's R for each forecasting horizon (1h-6h ahead) on the independent test dataset, which was never seen during training or validation.

In general, both models exhibit the expected trend of gradually increasing errors (MSE, MAE, NMSE) and decreasing correlation (R) as the forecast horizon extends. However, the PIT-Wind consistently achieves lower error values and slightly higher correlations across all horizons compared with the baseline Transformer. This indicates that embedding physical constraints not only improves overall accuracy but also enhances temporal stability. The PIT-Wind model provides more robust and reliable forecasts, maintaining stronger physical coherence and generalisation over multiple steps ahead.

\subsection{Model Performance Analysis}

In addition to predictive accuracy, the computational efficiency of both models was assessed. The proposed PIT-Wind model completed training in 366.83 seconds, achieving an average inference time per sample of 0.1038 ms with a standard deviation of 0.0037 ms. In comparison, the baseline Transformer required 267.06 seconds for training, with an average inference time per sample of 0.0959 ms and a standard deviation of 0.0040 ms. Both models were trained and evaluated under identical hardware conditions using an NVIDIA RTX 6000 Ada Generation GPU (49.1 GB VRAM) and 125 GB RAM. Despite the inclusion of physics-based constraints, the PIT-Wind demonstrated comparable inference efficiency and stable computational performance, highlighting its suitability for real-time wind power forecasting applications. A summary of the training and inference times for both models is presented in Table~\ref{tab:5}.

\begingroup
\footnotesize
\setlength{\tabcolsep}{2pt}
\renewcommand{\arraystretch}{1.1}
\begin{longtable}[]{@{}
  >{\raggedright\arraybackslash}p{(\columnwidth - 10\tabcolsep) * \real{0.1213}}
  >{\raggedright\arraybackslash}p{(\columnwidth - 10\tabcolsep) * \real{0.1057}}
  >{\raggedright\arraybackslash}p{(\columnwidth - 10\tabcolsep) * \real{0.1061}}
  >{\raggedright\arraybackslash}p{(\columnwidth - 10\tabcolsep) * \real{0.1667}}
  >{\raggedright\arraybackslash}p{(\columnwidth - 10\tabcolsep) * \real{0.1667}}
  >{\raggedright\arraybackslash}p{(\columnwidth - 10\tabcolsep) * \real{0.3335}}@{}}
\caption{Comparison of training, average inference times and average inference std dev per sample for both models}\label{tab:5} \\
\toprule
\textbf{Model} & \textbf{No. of Epochs} & \textbf{Training Time (s)} & \textbf{Avg Inference Time per Sample (ms)} & \textbf{Inference Std Dev per Sample (ms)} & \textbf{Environment} \\
\midrule
\endfirsthead
\toprule
\textbf{Model} & \textbf{No. of Epochs} & \textbf{Training Time (s)} & \textbf{Avg Inference Time per Sample (ms)} & \textbf{Inference Std Dev per Sample (ms)} & \textbf{Environment} \\
\midrule
\endhead
\bottomrule
\endlastfoot
PIT-Wind & 53/100 & 366.832 & 0.1038 & 0.0037 & NVIDIA RTX 6000 Ada Generation (49.1 GB VRAM), 125 GB RAM \\
Transformer & 68/100 & 267.062 & 0.0959 & 0.0040 & Same environment \\
\end{longtable}
\endgroup

\subsection{Detailed 24-Hour Forecasting Performance Analysis}

\begin{figure}[htbp]
\centering
\includegraphics[width=0.980\linewidth,height=.72\textheight,keepaspectratio]{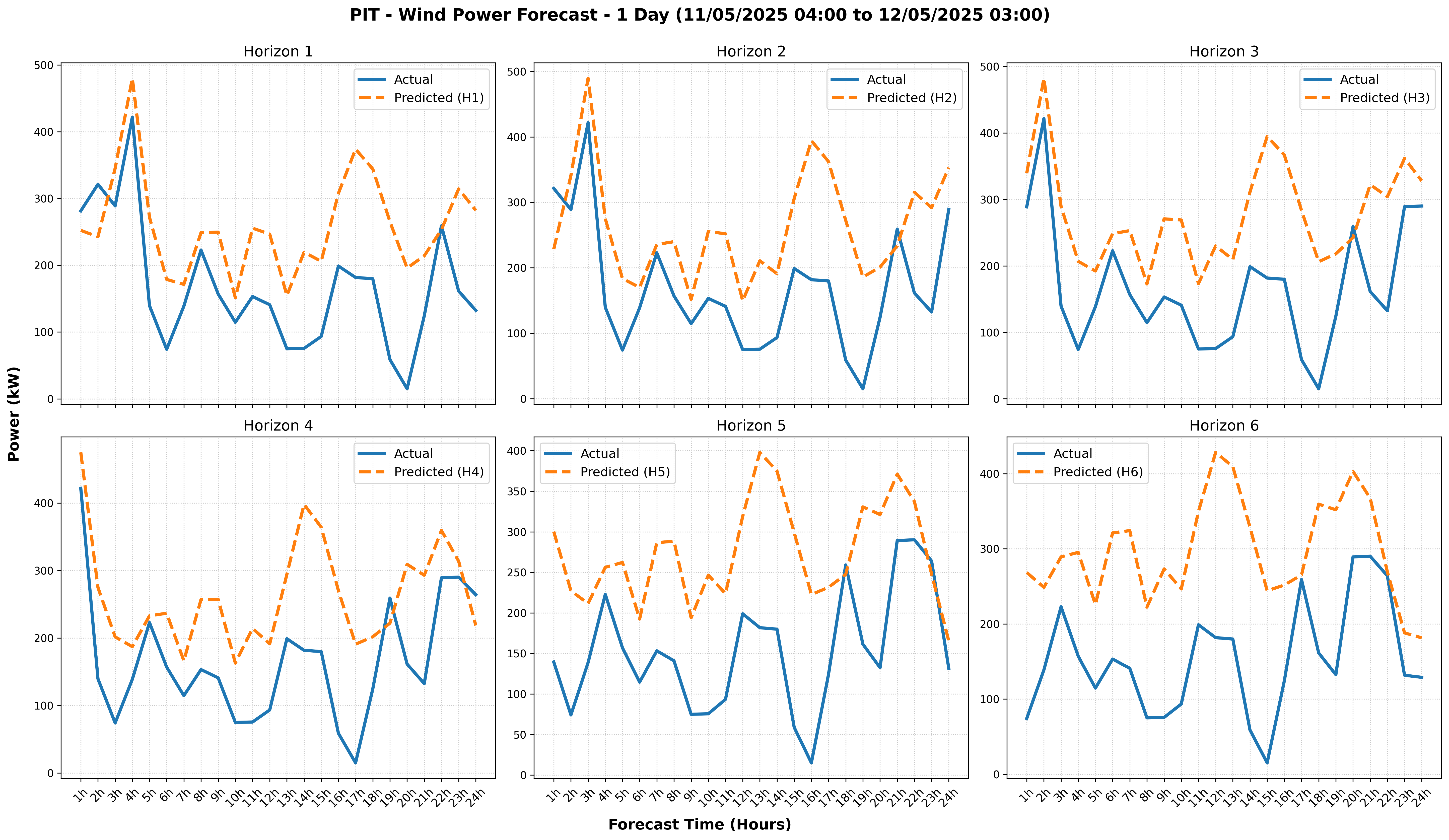}
\caption{PIT-Wind predictions for 6-hours ahead over a continuous 24-hour operational period}\label{fig:8}
\end{figure}

\begin{figure}[htbp]
\centering
\includegraphics[width=0.980\linewidth,height=.72\textheight,keepaspectratio]{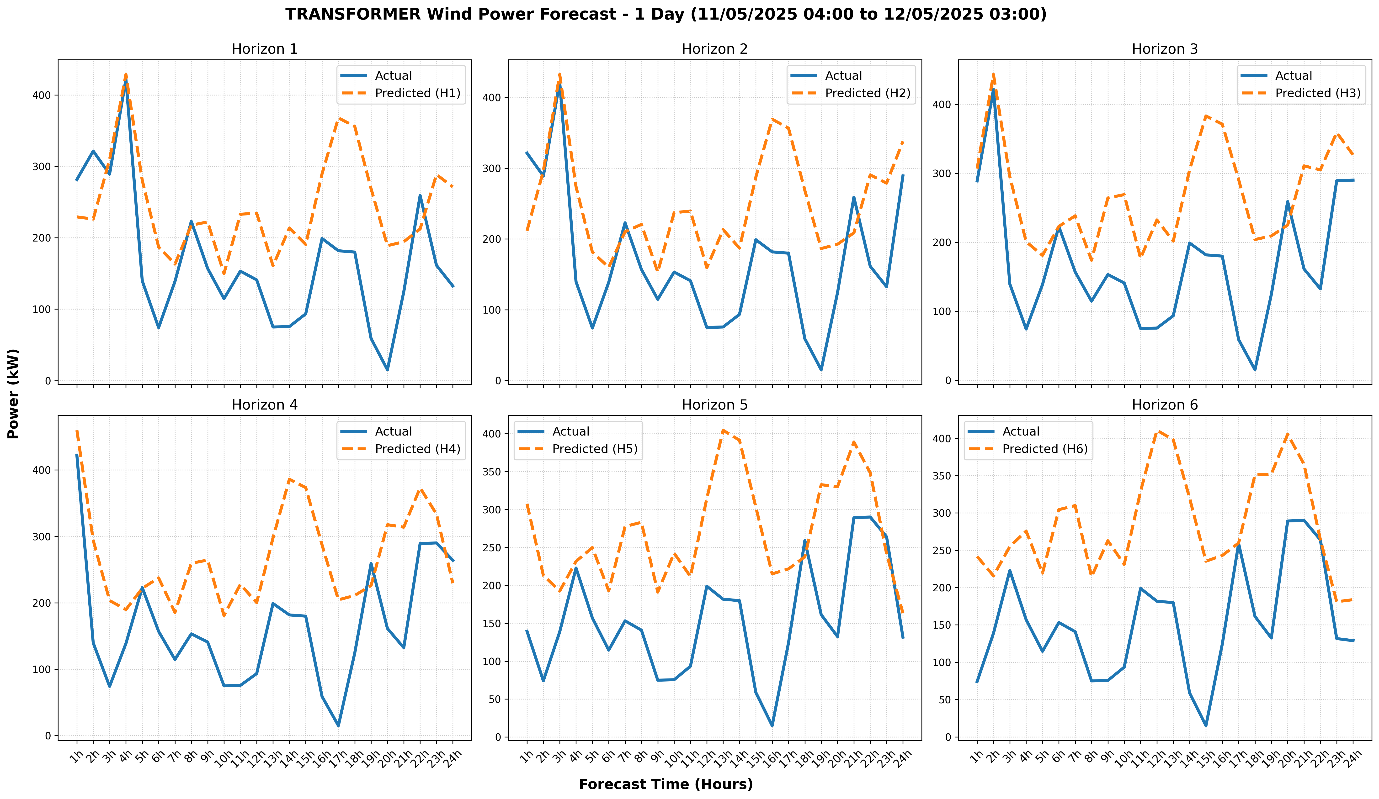}
\caption{Transformer predictions for 6-hours ahead over a continuous 24-hour operational period}\label{fig:9}
\end{figure}

To gain deeper insight into model performance at shorter horizons, rolling predictions over a 24-hour operational period for both the PIT-Wind and baseline Transformer models are presented in Figure~\ref{fig:8}. and Figure~\ref{fig:9}. respectively. These Figures illustrate predicted versus actual wind power generation across six consecutive forecasting horizons (1h-6h ahead). The visual comparisons clearly indicate that the PIT-Wind model closely follows the actual power variations, particularly at shorter horizons (Horizons 1-3), accurately capturing dynamic fluctuations and peak values. At longer horizons (Horizons 4-6), although the PIT-Wind slightly overestimates the observed values during periods of lower generation, it nonetheless maintains better overall responsiveness compared to the baseline Transformer. In contrast, the baseline Transformer predictions demonstrate a tendency towards smoother, more conservative estimates, which results in consistent underestimation of sharp power variations and peaks. This behavior underscores the importance of incorporating physics-based constraints, as exemplified by the PIT-Wind, for achieving physically realistic predictions that align closely with operational scenarios. These observations reinforce the quantitative metrics discussed earlier Table, specifically highlighting for PIT-Wind with lower error values for MSE, MAE, NMSE and higher R\textsuperscript{2}, confirming its superior performance for short-term wind power forecasting.

\subsection{Interpretation of Training vs. Validation Loss Curves}

Figures 10 and 11 presents the training and validation loss for the Transformer and PIT-Wind models, respectively. Both models exhibit a sharp decline in loss during the initial epochs, indicating efficient early learning and proper convergence behaviour. The PIT-Wind model maintains a consistently low and closely aligned training and validation loss, signifying strong generalisation and the absence of overfitting. The inclusion of physics-based constraints acts as an effective regularised, guiding the optimisation toward physically consistent and data-faithful solutions.

The baseline Transformer also demonstrates rapid convergence with slightly lower training loss values; however, it's purely data-driven nature means it lacks any mechanism to enforce adherence to physical laws. Consequently, while the Transformer achieves good predictive accuracy, the PIT-Wind model attains a more balanced performance achieving comparable accuracy while ensuring physical plausibility, making it more reliable for real-world wind-power forecasting applications.

\begin{figure}[htbp]
\centering
\includegraphics[width=0.961\linewidth,height=.72\textheight,keepaspectratio]{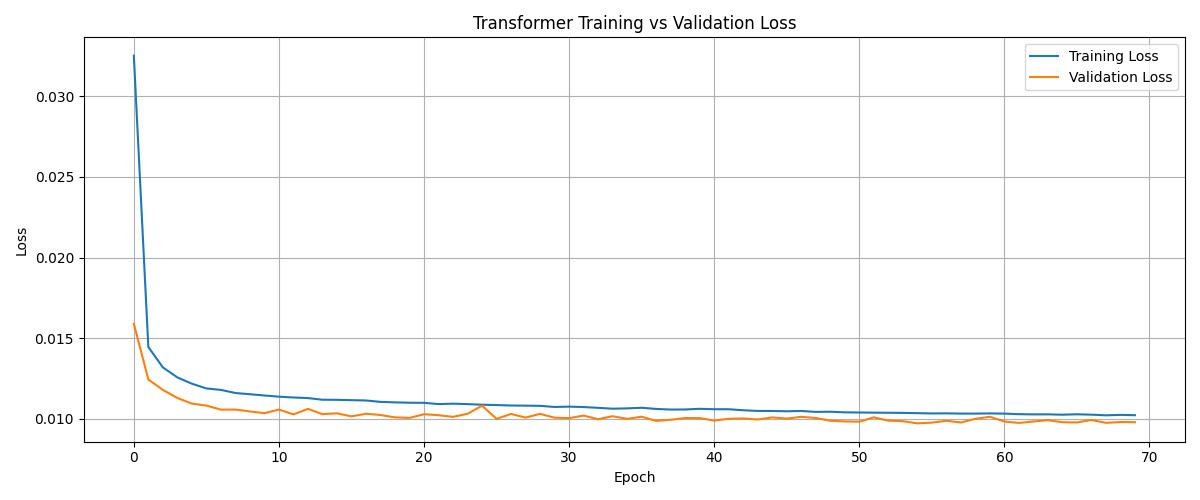}
\caption{Training and validation loss curves for base transformer model}\label{fig:10}
\end{figure}

\begin{figure}[htbp]
\centering
\includegraphics[width=0.980\linewidth,height=.72\textheight,keepaspectratio]{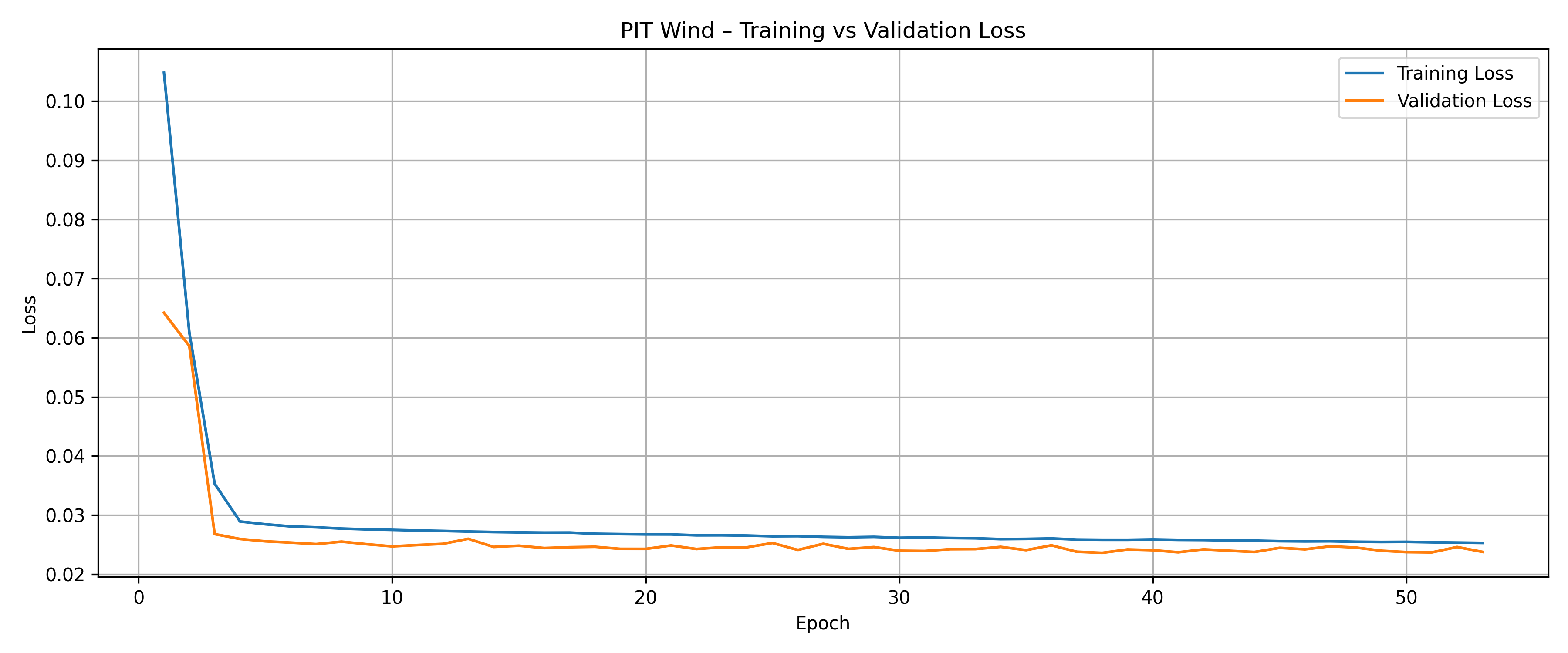}
\caption{Training and validation loss curves for PIT-wind model}\label{fig:11}
\end{figure}

\subsection{SHAP Analysis of Transformer Model}

\begin{figure}[htbp]
\centering
\includegraphics[width=0.762\linewidth,height=.32\textheight,keepaspectratio]{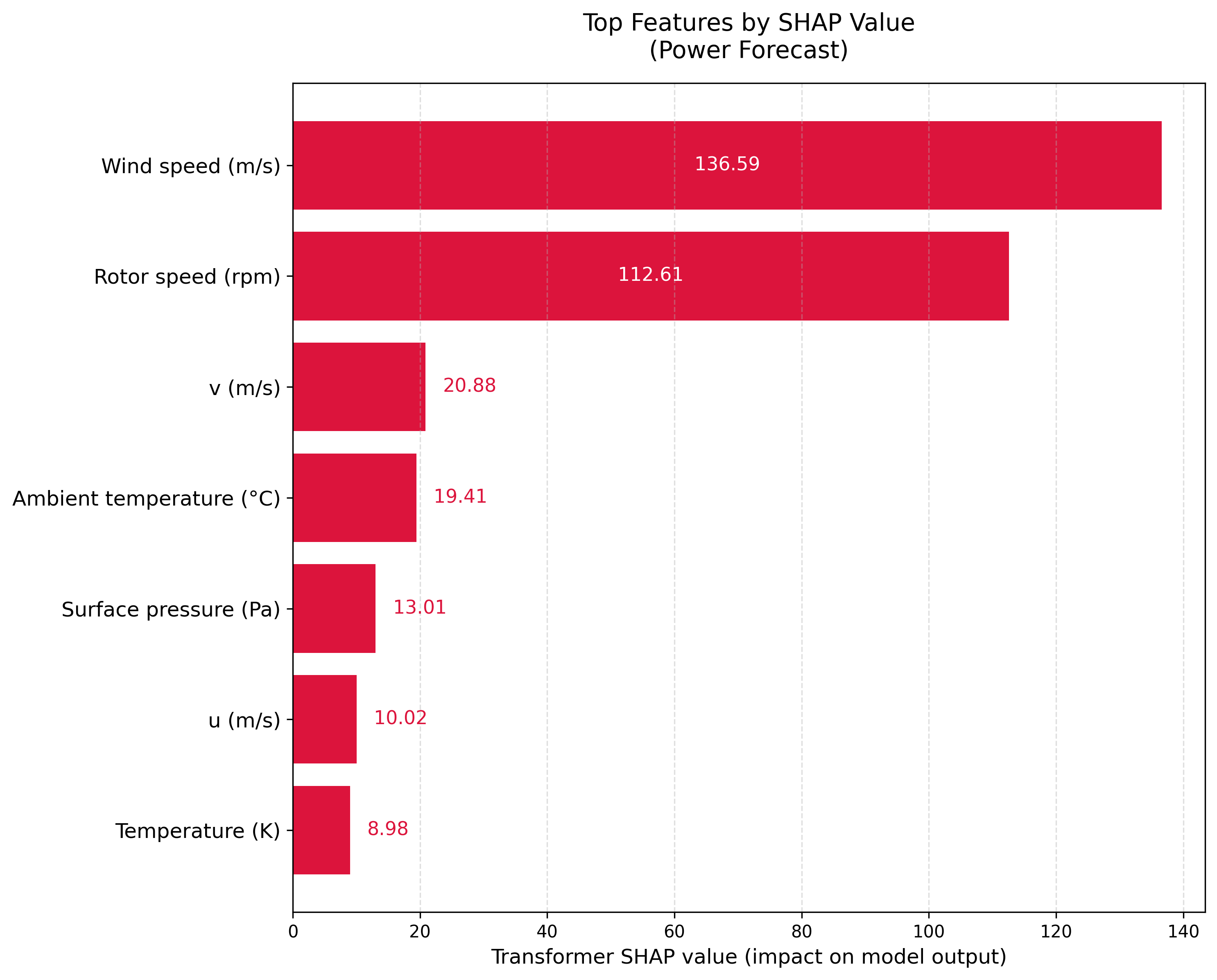}
\par\medskip
\includegraphics[width=0.747\linewidth,height=.32\textheight,keepaspectratio]{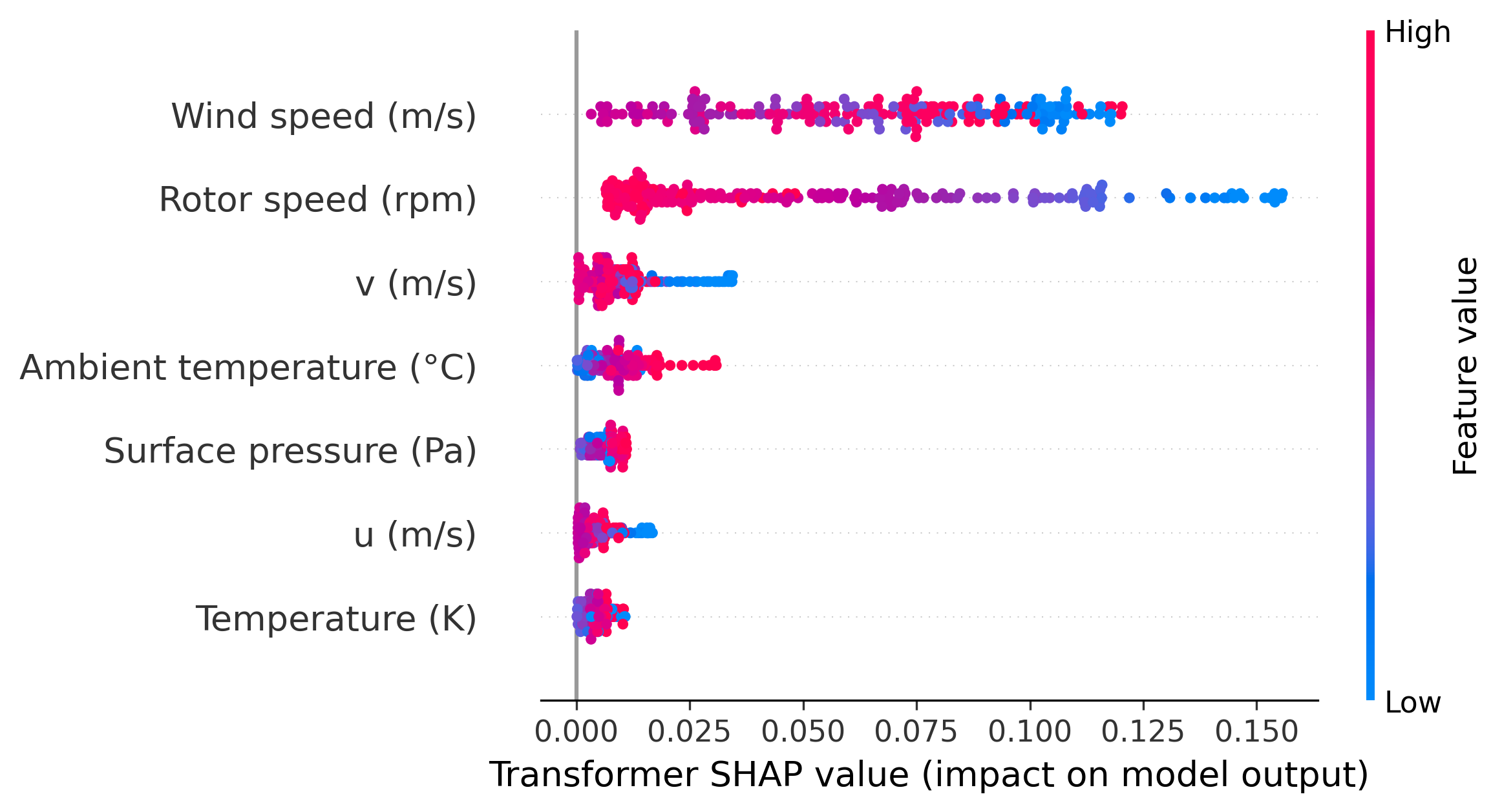}
\caption{SHAP summary and beeswarm plots for transformer model}\label{fig:12}
\end{figure}

To evaluate the interpretability and physical plausibility of the baseline Transformer model's predictions, SHAP analysis was performed using summary and \emph{beeswarm} plots (see Figure~\ref{fig:12}). The SHAP summary plot ranks feature by their mean absolute SHAP values, revealing that Wind speed and Rotor speed (Hourly, SCADA) are the dominant contributors to wind power forecasts. Additional features, such as ambient temperature, surface pressure, and wind vector components (u, v), play secondary but still measurable roles. The beeswarm plot further illustrates the consistent impact of these variables across samples, with higher Wind speed and Rotor speed values generally associated with positive contributions to predicted power output. The clear prioritisation of physically meaningful features demonstrates that the Transformer model captures the core relationships underlying wind power generation.

\subsection{SHAP Analysis of PIT-Wind Model}

\begin{figure}[htbp]
\centering
\includegraphics[width=0.748\linewidth,height=.32\textheight,keepaspectratio]{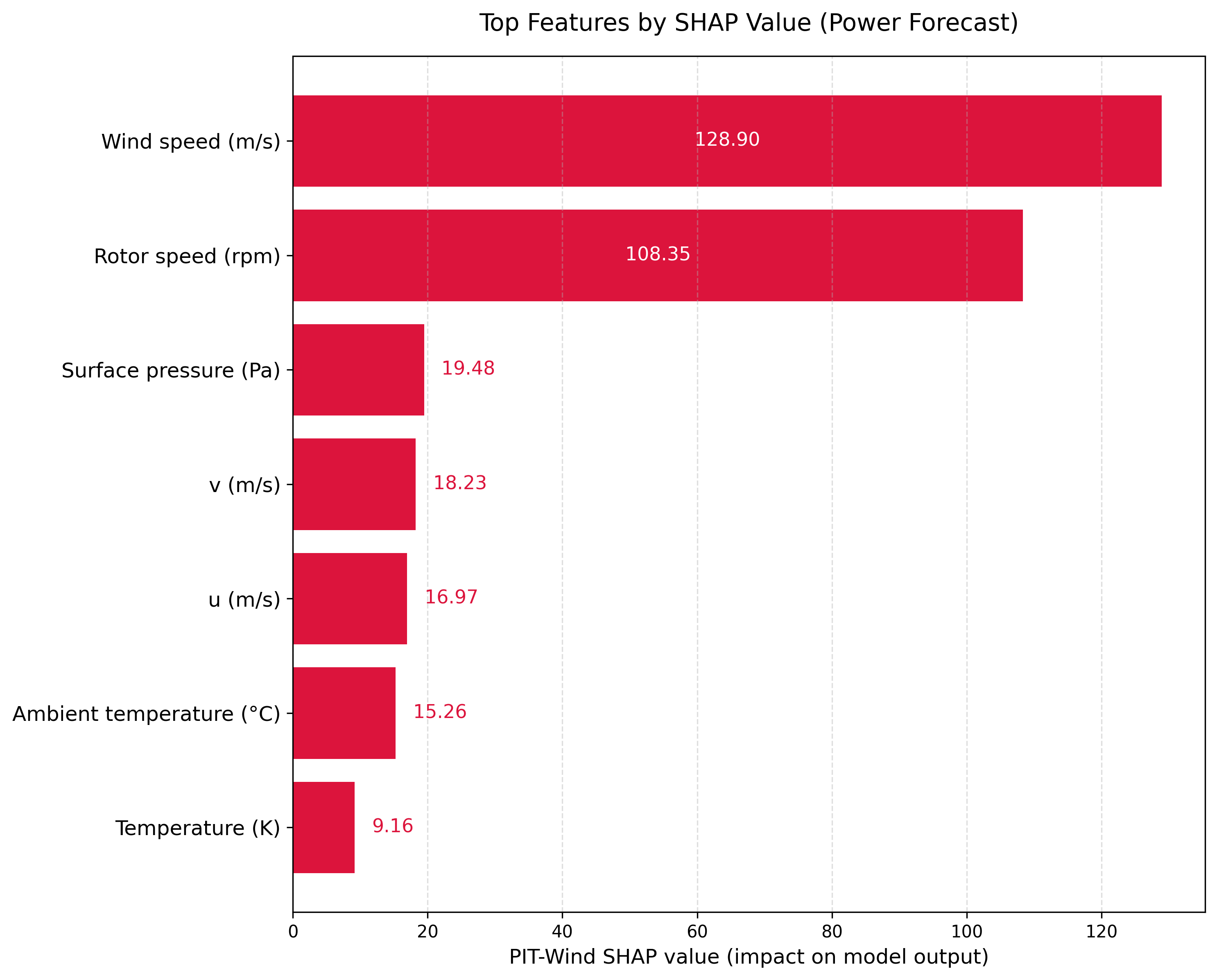}
\par\medskip
\includegraphics[width=0.753\linewidth,height=.32\textheight,keepaspectratio]{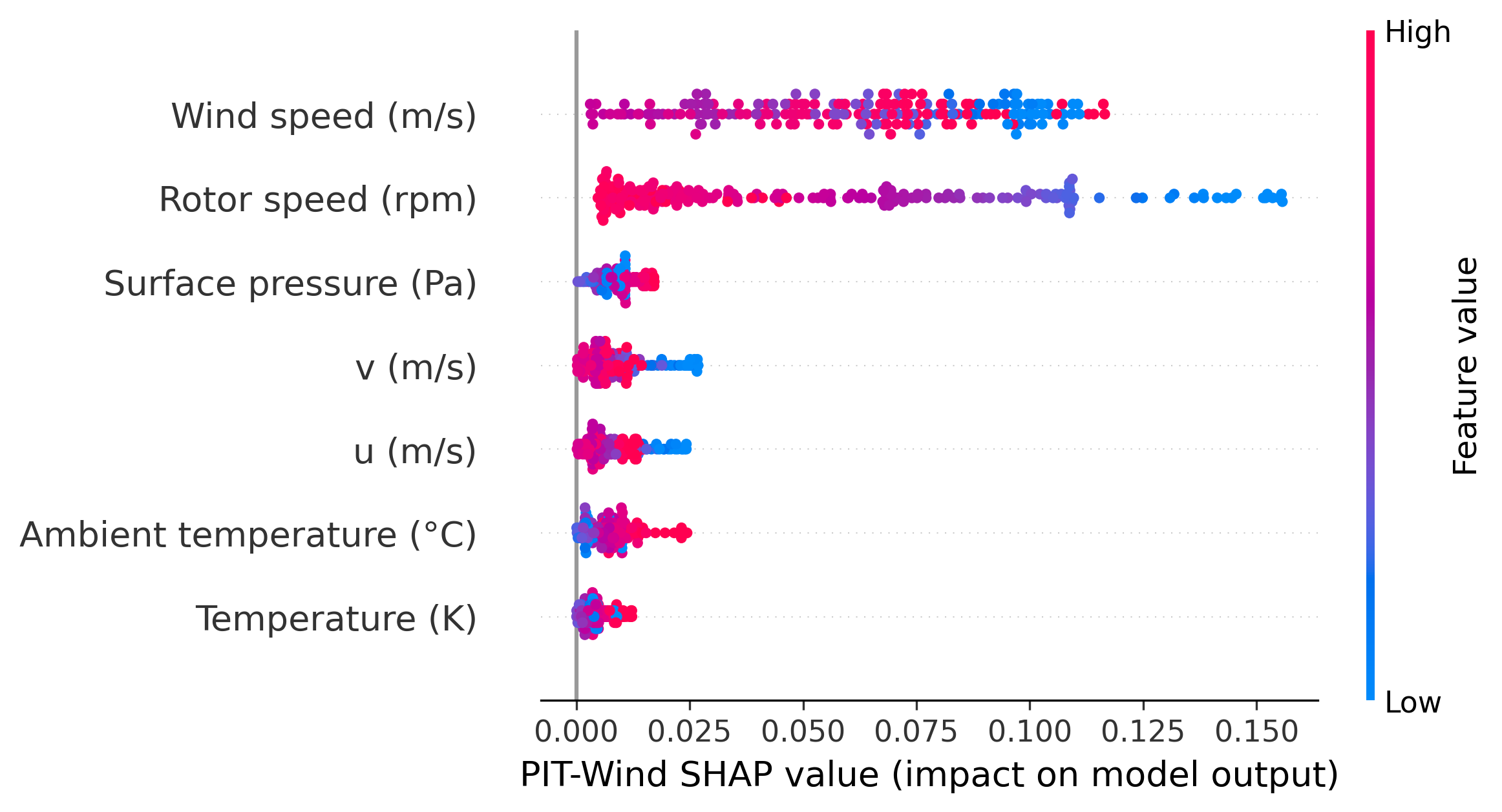}
\caption{SHAP summary and beeswarm plots for PIT-Wind model}\label{fig:13}
\end{figure}

A similar SHAP analysis was conducted for the PIT-Wind model, as presented in Figure~\ref{fig:13}. Here again, Wind speed and Rotor speed (Hourly, SCADA) emerge as the most influential features, closely mirroring the physical laws that govern wind energy conversion. The mean SHAP values for these features remain high, while other inputs like ambient temperature and surface pressure maintain notable importance. The \emph{beeswarm} plot for the PIT-Wind shows a slightly more concentrated and consistent distribution of SHAP values for the dominant features, suggesting that the model leverages these physical predictors in a more stable and interpretable manner across different samples and prediction horizons. This reflects the intended effect of embedding the wind power equation within the PIT-Wind loss function, ensuring that domain knowledge actively guides the learning process. It is evident from both sets of SHAP plots that the Transformer and PIT-Wind models successfully identify the primary physical drivers of wind power output. The PIT-Wind further reinforces this alignment by structurally incorporating physical constraints during training, as reflected in the sustained dominance and concentration of physically relevant features in its SHAP analysis. While both models demonstrate strong interpretability, the PIT-Wind SHAP results appear marginally more focused, indicating a potential improvement in how consistently the model relies on core physical relationships. Nevertheless, it is important to recognize that SHAP plots, by themselves, cannot conclusively establish one model's superiority. Instead, they provide valuable assurance that both models remain physically meaningful, transparent, and trustworthy key requirements for deployment in real-world wind power forecasting.

\subsection{Shapiro-Wilk Test Findings}

The results of the Shapiro-Wilk test, as discussed in Section 3.6, are presented in Table~\ref{tab:6}. The test was applied to the prediction residuals of both the models to determine if their distributions deviate from normality. Both models produced p-values well below the 0.05 threshold, clearly indicating that the prediction errors do not follow a normal distribution. This outcome is consistent with prior analyses and justifies the use of non-parametric statistical tests for subsequent model comparisons.

\begingroup
\small
\setlength{\tabcolsep}{3pt}
\renewcommand{\arraystretch}{1.15}
\begin{longtable}[]{@{}
  >{\raggedright\arraybackslash}p{(\columnwidth - 4\tabcolsep) * \real{0.4018}}
  >{\raggedright\arraybackslash}p{(\columnwidth - 4\tabcolsep) * \real{0.2335}}
  >{\raggedright\arraybackslash}p{(\columnwidth - 4\tabcolsep) * \real{0.3646}}@{}}
\caption{Shapiro-wilk test results for normality assessment of model predictions}\label{tab:6} \\
\toprule
\begin{minipage}[b]{\linewidth}\raggedright
\textbf{Model}
\end{minipage} & \begin{minipage}[b]{\linewidth}\raggedright
\textbf{Statistic}
\end{minipage} & \begin{minipage}[b]{\linewidth}\raggedright
\textbf{P-value}
\end{minipage} \\
\midrule
\endfirsthead
\toprule
\begin{minipage}[b]{\linewidth}\raggedright
\textbf{Model}
\end{minipage} & \begin{minipage}[b]{\linewidth}\raggedright
\textbf{Statistic}
\end{minipage} & \begin{minipage}[b]{\linewidth}\raggedright
\textbf{P-value}
\end{minipage} \\
\midrule
\endhead
\bottomrule
\endlastfoot
PIT-Wind & 0.893553 & 2.87\ensuremath{\times}\,10\textsuperscript{-50} \\
Transformer & 0.908475 & 9.88\,\ensuremath{\times}\,10\textsuperscript{-48} \\
\end{longtable}
\endgroup

\subsection{Kruskal-Wallis Test Results}

The Kruskal-Wallis test, as discussed in Section 3.7, was applied to evaluate whether there were statistically significant differences in the performance between the two models. As shown, the Kruskal-Wallis test yielded a highly significant result: H-statistic: 69.6222, p-value: 7.1825\,\ensuremath{\times}\,10\textsuperscript{-17}, indicating that at least one model demonstrates significantly different forecasting performance compared to the other. These findings motivate further pairwise analysis using the Wilcoxon Signed-Rank Test to determine the direction and nature of these differences.

\subsection{Wilcoxon Signed-Rank Test Results}

The Wilcoxon Signed-Rank Test was employed to assess whether the differences in predictions between the PIT-Wind and baseline Transformer models are statistically significant, as discussed in Section 3.8. Table~\ref{tab:7}. presents the pairwise comparison results, where the p-value for the comparison between the two models is very small. This extremely small p-value, far below the conventional 0.05 threshold, indicates a highly significant difference in forecasting performance between the PIT-Wind and the baseline Transformer. These findings confirm that the improvements observed in the PIT-Wind model's performance are not due to random chance but reflect a robust and statistically significant enhancement over the baseline Transformer. The Wilcoxon test result, in combination with the previous Kruskal-Wallis test, provides strong evidence that embedding physical constraints within the model leads to measurable gains in predictive accuracy and reliability for wind power forecasting.

\begingroup
\small
\setlength{\tabcolsep}{3pt}
\renewcommand{\arraystretch}{1.15}
\begin{longtable}[]{@{}
  >{\raggedright\arraybackslash}p{(\columnwidth - 4\tabcolsep) * \real{0.3348}}
  >{\raggedright\arraybackslash}p{(\columnwidth - 4\tabcolsep) * \real{0.3315}}
  >{\raggedright\arraybackslash}p{(\columnwidth - 4\tabcolsep) * \real{0.3337}}@{}}
\caption{Wilcoxon signed-rank test p-values for pairwise comparison of model predictions}\label{tab:7} \\
\toprule
\begin{minipage}[b]{\linewidth}\raggedright
\textbf{Reference Model}
\end{minipage} & \begin{minipage}[b]{\linewidth}\raggedright
PIT-Wind
\end{minipage} & \begin{minipage}[b]{\linewidth}\raggedright
Transformer
\end{minipage} \\
\midrule
\endfirsthead
\toprule
\begin{minipage}[b]{\linewidth}\raggedright
\textbf{Reference Model}
\end{minipage} & \begin{minipage}[b]{\linewidth}\raggedright
PIT-Wind
\end{minipage} & \begin{minipage}[b]{\linewidth}\raggedright
Transformer
\end{minipage} \\
\midrule
\endhead
\bottomrule
\endlastfoot
PIT-Wind & -\/-\/- & 0.00 \\
Transformer & 0.00 & -\/-\/- \\
\end{longtable}
\endgroup

\subsection{Uncertainty Analysis of Evaluation Metrics (95\% CIs)}

Bootstrapped 95\% CIs show that PIT-Wind achieves consistently lower error than the baseline Transformer. For MSE, PIT-Wind does not overlap with the Transformer's interval; likewise for MAE and NMSE. These non-overlapping intervals indicate a clear and practically meaningful advantage for PIT-Wind on error metrics. For Pearson's R, PIT-Wind and the Transformer show a small overlap (\ensuremath{\approx} 0.718--0.719), suggesting a modest correlation gain that may not be statistically distinct. Overall, the CI analysis confirms that the PIT-Wind model provides more precise and reliable predictions, as illustrated in Table~\ref{tab:8}, which summarises the uncertainty ranges for all evaluated metrics.

\begingroup
\small
\setlength{\tabcolsep}{3pt}
\renewcommand{\arraystretch}{1.15}
\begin{longtable}[]{@{}
  >{\raggedright\arraybackslash}p{(\columnwidth - 8\tabcolsep) * \real{0.1651}}
  >{\raggedright\arraybackslash}p{(\columnwidth - 8\tabcolsep) * \real{0.2654}}
  >{\raggedright\arraybackslash}p{(\columnwidth - 8\tabcolsep) * \real{0.2001}}
  >{\raggedright\arraybackslash}p{(\columnwidth - 8\tabcolsep) * \real{0.1693}}
  >{\raggedright\arraybackslash}p{(\columnwidth - 8\tabcolsep) * \real{0.2001}}@{}}
\caption{CIs (95 \%) for model performance metrics. Non-overlapping confidence intervals indicate statistically significant differences in model performance, while overlapping intervals suggest statistically similar performances.}\label{tab:8} \\
\toprule
\begin{minipage}[b]{\linewidth}\raggedright
\textbf{Model}
\end{minipage} & \begin{minipage}[b]{\linewidth}\raggedright
\textbf{MSE 95\% CI}
\end{minipage} & \begin{minipage}[b]{\linewidth}\raggedright
\textbf{MAE 95\% CI}
\end{minipage} & \begin{minipage}[b]{\linewidth}\raggedright
\textbf{NMSE 95\% CI}
\end{minipage} & \begin{minipage}[b]{\linewidth}\raggedright
\textbf{Pearson R 95\% CI}
\end{minipage} \\
\midrule
\endfirsthead
\toprule
\begin{minipage}[b]{\linewidth}\raggedright
\textbf{Model}
\end{minipage} & \begin{minipage}[b]{\linewidth}\raggedright
\textbf{MSE 95\% CI}
\end{minipage} & \begin{minipage}[b]{\linewidth}\raggedright
\textbf{MAE 95\% CI}
\end{minipage} & \begin{minipage}[b]{\linewidth}\raggedright
\textbf{NMSE 95\% CI}
\end{minipage} & \begin{minipage}[b]{\linewidth}\raggedright
\textbf{Pearson R 95\% CI}
\end{minipage} \\
\midrule
\endhead
\bottomrule
\endlastfoot
PIT-Wind & (158209.941, 160669.978) & (282.315, 284.472) & (0.523, 0.532) & (0.718, 0.723) \\
Transformer & (164565.713, 167067.416) & (289.116, 291.275) & (0.544, 0.554) & (0.714, 0.719) \\
\end{longtable}
\endgroup

\subsection{Prediction Interval Analysis Across Forecast Horizons}

\begin{figure}[htbp]
\centering
\includegraphics[width=0.980\linewidth,height=.72\textheight,keepaspectratio]{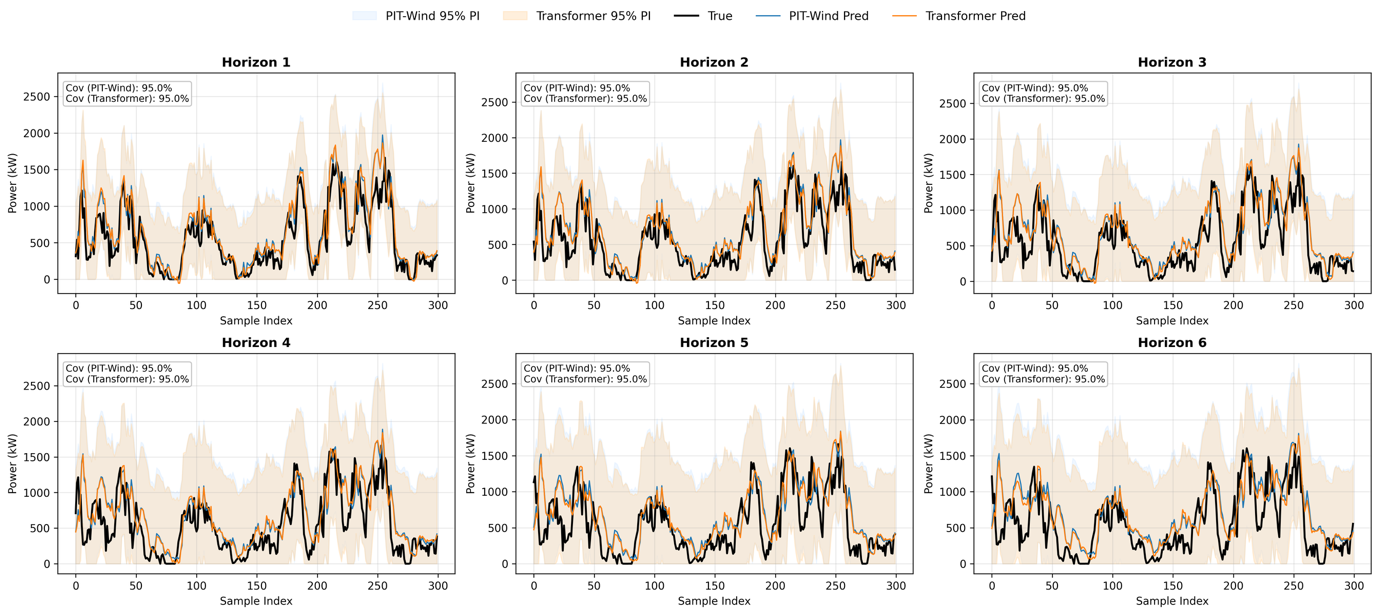}
\caption{95\% PIs for PIT-Wind and Transformer models across six forecast horizons. Narrower intervals and higher coverage stability demonstrate improved uncertainty calibration in the PIT-Wind model}\label{fig:14}
\end{figure}

Figure~\ref{fig:14} presents the 95\% PIs for both models across six forecast horizons, where each subplot illustrates the temporal evolution of predicted and observed wind power. The black solid line represents the true measured power output, while the blue and orange lines correspond to the PIT-Wind and Transformer model predictions, respectively. The shaded regions highlight the associated 95\% uncertainty bounds, with the light blue band denoting the PIT-Wind interval and the light orange band indicating the Transformer interval. These colors collectively depict the models' predictive spread, allowing a visual comparison of forecast confidence and calibration across horizons. Both models maintain the target 95\% coverage probability, confirming that their uncertainty estimates are statistically consistent.

\section{Discussion}

Following the comprehensive evaluation of the PIT-Wind and baseline Transformer models, the results demonstrate that embedding physical constraints directly into the Transformer's loss function significantly enhances forecasting performance and reliability. The PIT-Wind model, designed to integrate both the wind power equation and the ideal gas law, consistently outperformed the baseline model across all evaluation metrics. These improvements were achieved under cross-turbine generalisation conditions, highlighting the model's robustness and adaptability when applied to operationally independent datasets. Our comparative analysis involved key performance metrics R\textsuperscript{2}, MSE, NMSE, MAE, RMSE, Pearson correlation, Fac2, and Kendall Tau to comprehensively assess both accuracy and generalisability. Among the models assessed, the PIT-Wind consistently outperformed the standard Transformer baseline across most metrics. Specifically, the PIT-Wind achieved an MAE of 283.396, MSE of 159,435, RMSE of 395.482, R\textsuperscript{2} of 0.472, Pearson correlation of 0.718, and Fac2 of 0.530 when trained on data from Turbine 2 and tested on a completely independent Turbine 6 over a 6-hour forecast horizon. These results highlight the model\textquotesingle s ability to deliver physically meaningful and generalisable predictions, even under challenging cross-turbine validation protocols.

To ensure statistical rigor, we first applied the Shapiro-Wilk test to assess normality in the residuals of both models, with p-values well below 0.05 for all cases, confirming non-normality. This justified our use of non-parametric statistical tests for model comparison. The Kruskal-Wallis test indicated statistically significant differences between model performances (H-statistic = 69.622, p \textless{} 7.18x10\textsuperscript{-17}). Pairwise comparison using the Wilcoxon Signed-Rank Test further confirmed the superiority of the PIT-Wind over the baseline (p = 0.00), supporting the robustness of the observed improvements.

From the uncertainty perspective, the bootstrapped 95\% CIs provided additional insights into the robustness of the predictions. Across all primary metrics (MSE, MAE, NMSE, and Pearson's R), the PIT-Wind exhibited narrower intervals than the baseline Transformer, indicating greater precision and reduced variability in model outcomes. Importantly, the CIs of the two models did not overlap for the major error metrics, demonstrating that the performance improvements are not only statistically significant but also practically relevant. The marginal overlap observed in the Pearson correlation intervals suggests that both models maintain comparable linear correlation behaviour, although the PIT-Wind still demonstrates a slight advantage in predictive alignment. These CI-based findings confirm that the proposed model achieves both accuracy and stability while reducing uncertainty in its forecasts. Complementing this, the 95\% PIs across the six forecasting horizons (Figure~\ref{fig:12}) further validated the consistency and calibration of the PIT-Wind predictions. Both models achieved the target 95\% coverage probability, confirming that their uncertainty bounds are statistically well-calibrated. However, the PIT-Wind produced tighter and more stable prediction intervals than the baseline Transformer, particularly at shorter horizons (1h--3h). This reflects the regularising effect of the embedded physical constraints, which guide the network to produce confidence-bounded forecasts that remain physically realistic. The Transformer, by contrast, exhibited broader and more fluctuating intervals, suggesting greater uncertainty and weaker calibration over longer horizons. These results confirm that the PIT-Wind is not only more accurate but also provides more reliable uncertainty estimates an essential feature for real-world deployment in operational forecasting systems.

In terms of interpretability, SHAP analysis was employed to identify the most influential variables contributing to model predictions. The SHAP summary and \emph{beeswarm} plots highlighted that wind speed, rotor speed, and ambient temperature as dominant predictors variables that align with fundamental wind energy physics. However, the PIT-Wind demonstrated a more stable and concentrated attribution pattern, signifying that its predictions are driven more consistently by physically meaningful relationships. This confirms that the inclusion of physics-based constraints does not impede the learning process but instead guides it towards more interpretable and physically grounded representations. When analysing computational efficiency, the PIT-Wind model required a slightly longer training duration than the baseline Transformer, primarily due to the additional physics-based constraints integrated into its loss function. However, it achieved convergence in fewer epochs, reflecting a more stable and guided optimisation process. The marginal difference in inference time between the two models (both remaining well below 1ms per sample) confirms that incorporating physical consistency does not compromise computational performance. Overall, the PIT-Wind maintains real-time feasibility while offering improved physical reliability and stability during training.

The combined evidence from statistical testing, CIs and PIs analyses, and explainability evaluation underscores the robustness of the proposed framework. The PIT-Wind model delivers consistently lower error margins, narrower uncertainty ranges, and improved interpretability compared with the purely data-driven Transformer. Its ability to generalise across turbines while maintaining physical coherence represents a key advancement for physics-informed deep learning in renewable energy forecasting. The PIT-Wind establishes a balance between accuracy, physical interpretability, and uncertainty control. The findings confirm that embedding domain knowledge within the learning process enhances both predictive skill and reliability, addressing a long-standing challenge in wind energy modelling. The results presented here not only advance the SoTA in transformer-based forecasting but also provide a replicable foundation for future research aiming to integrate physical equations within modern DL architectures.

\section{Conclusion}

In this work, we developed and rigorously evaluated a PIT-Wind framework for multi-step wind power forecasting, specifically targeting the critical challenge of cross-turbine generalisation. By integrating the fundamental wind power equation together with the ideal gas law directly into the neural network loss function, our methodology ensures that model predictions remain physically plausible while achieving robust accuracy across turbines subject to variable operating conditions. The approach leverages a comprehensive dataset from the Kelmarsh wind farm, encompassing over five years of SCADA and ERA5 meteorological measurements from two turbines, and adopts a sliding-window, multi-output sequence learning strategy to enable 6-step ahead forecasting of wind power, wind speed, and air density.

To ensure transparency, interpretability, and practical relevance, model evaluation extends beyond classical metrics MAE, MSE, NMSE, RMSE, R\textsuperscript{2}, Pearson's R, Fac2, NMAE, and Kendall's tau by incorporating uncertainty analysis through bootstrapped CIs and PIs, SHAP analysis and robust statistical testing via the Shapiro-Wilk, Kruskal-Wallis, and Wilcoxon signed-rank tests. The PIT-Wind, trained on one turbine and tested on a completely independent turbine, consistently outperformed a standard Transformer baseline, achieving a lower MAE, MSE and RMSE, as well as a higher R\textsuperscript{2} and Fac2. These improvements are particularly significant in the context of cross-turbine, cross-site forecasting a scenario that mirrors real-world operational deployment far more closely than single-site benchmarks.

Key conclusions can be drawn from our study:

\begin{itemize}
\item
  The PIT-Wind demonstrates a compelling ability to transfer predictive skill from one turbine to another, reflecting both the physical laws governing wind energy and the practical realities of operational wind farms. This generalisation capability is underpinned by explicit physical constraints in the loss function, namely the wind power equation and the ideal gas law, setting a new standard for trustworthy, scalable AI in wind power forecasting.
\item
  The reliability of model improvements is confirmed through non-parametric statistical testing, with the Kruskal-Wallis and Wilcoxon signed-rank tests both indicating that the performance gains of the PIT-Wind over the baseline Transformer are highly significant. This statistical rigor, combined with SHAP-based explainability, supports transparent model selection for operational decision-making.
\item
  SHAP analysis highlights that wind speed, rotor speed, and ambient temperature are consistently the dominant predictors across both models. However, the PIT-Wind exhibits a more focused attribution to physically relevant features, further validating the value of incorporating physics-based constraints into DL models for renewable energy.
\item
  In contrast to recent literature, which has often evaluated PINN and wavelet-augmented transformer models on either simulated data, intra-farm, or single-site settings (e.g., Raissi et al., 2019; Gijón et al., 2023; Nascimento et al., 2023), our PIT-Wind is rigorously validated in a true cross-turbine, cross-site scenario. The model achieves comparable or superior accuracy under these more challenging conditions and uniquely combines physical consistency, explainability, and statistical validation bridging several gaps identified in prior work.
\item
  The PIT-Wind not only improves forecasting accuracy and physical realism but also maintains practical computational efficiency, with fast inference and stable training dynamics. These characteristics support its suitability for integration into real-time wind farm operations, providing both reliable predictions and interpretable outputs for system operators.
\end{itemize}

The PIT-Wind model core innovation lies in its direct integration of the fundamental wind power equation and the ideal gas law into the neural network loss function, ensuring that all forecasts are physically plausible and grounded in domain knowledge. While this enables robust cross-turbine generalisation and improved interpretability, future work should focus on extending the framework to handle rare or extreme events and on improving uncertainty quantification for even greater model reliability in operational settings. In particular, the framework can be extended by incorporating advanced architectures such as Physics-Informed Fourier Graph Neural Networks, which are well-suited for capturing both spatial and temporal dependencies in wind power data. Other promising directions include hybrid approaches with reinforcement learning for probabilistic forecasting, federated learning for privacy-preserving multi-site deployment, and broader benchmarking on additional wind farms and climates. Strengthening integration with operational SCADA platforms and developing domain-adapted explainability tools will be essential for industrial-scale adoption.

Overall, this study establishes the PIT-Wind as a SoTA solution for physically consistent, generalisable wind power forecasting in realistic operational settings. By integrating advanced AI, domain-specific physics, rigorous statistical evaluation, and model explainability, our framework offers a robust and interpretable solution for reliable wind power forecasting in real-world operational settings.

\section*{Authorship Statement}

Mohammad Abdul Baseer: Writing original draft, Visualization, Validation, Methodology, Investigation, Data curation, Conceptualization. James Mandy: Conceptualization, Software, Resources, Methodology, Investigation, Formal analysis, Data curation. Prashant Kumar: Writing review \& editing, Supervision, Project administration, Formal analysis, Visualization. Erick Giovani Sperandio Nascimento: Conceptualization, Writing original draft, review \& editing, Visualization, Validation, Supervision, Software, Resources, Project administration, Methodology, Funding acquisition, Formal analysis.

\section*{Acknowledgements}

The authors express their sincere appreciation to the Surrey Institute for People-Centred Artificial Intelligence (PAI) and the Global Centre for Clean Air Research (GCARE) at the University of Surrey, United Kingdom, for their valuable support and resources. We also thank the National Council for Scientific and Technological Development (CNPq, Brazil) for their support, as Erick G. Sperandio Nascimento is a CNPq technological development fellow (Proc. 308963/2022-9). PK acknowledges the support received through the RECLAIM Network Plus (EP/W034034/1), GP4Streets (APP44894), GreenCities (NE/X002799/1), GREENIN Micro Network Plus (APP55977), and UGPN-funded GREENICON projects.

\FloatBarrier

\end{document}